\documentclass[11pt]{article}

\usepackage[final]{acl}

\usepackage{times}
\usepackage{latexsym}
\usepackage[T1]{fontenc}
\usepackage[utf8]{inputenc}
\usepackage{microtype}
\usepackage{inconsolata}
\usepackage{graphicx}
\usepackage{enumitem}
\usepackage{booktabs}
\usepackage{array}
\usepackage{multirow}
\usepackage{amsmath}
\usepackage{amssymb}
\usepackage{xcolor}
\usepackage{placeins}
\usepackage[most]{tcolorbox}
\usepackage{todonotes}
\newif\ifdraftmode
\draftmodefalse

\definecolor{chgcolor}{HTML}{1B8A3A}
\newif\ifshowchanges
\showchangesfalse
\newcommand{\chg}[1]{\ifshowchanges\textcolor{chgcolor}{#1}\else#1\fi}
\definecolor{chgfbcolor}{HTML}{E07B00}

\newcommand{\sd}[1]{{\tiny$\pm$#1}}

\newcommand{\projname}{PLAIDEval}
\newcommand{\loose}{\textsc{loose}}
\newcommand{\strct}{\textsc{strict}}
\newcommand{\ty}[1]{\texttt{\small #1}}
\newcommand{\yes}{\ensuremath{\checkmark}}
\newcommand{\no}{\ensuremath{\times}}

\definecolor{ragR}{HTML}{E06666}
\definecolor{ragY}{HTML}{FFD966}
\definecolor{ragG}{HTML}{93C47D}
\newcommand{\rag}[1]{%
  \ifx r#1\colorbox{ragR}{\phantom{X}}\else
  \ifx y#1\colorbox{ragY}{\phantom{X}}\else
  \ifx g#1\colorbox{ragG}{\phantom{X}}\fi\fi\fi}

\title{\projname: A Prompt-Level Axis-controlled Instruction Dataset\\for Instruction Following with Uniform Evaluation Verifiers}

\author{Sara Rosenthal, Siva Sankalp Patel, Kshitij Fadnis \\ \textbf{Sadhana Kumaravel, Danish Contractor} \\
IBM Research - AI \\
\texttt{sjrosenthal@us.ibm.com}
}

\begin{document}
\maketitle

\begin{abstract}

Instruction-following (IF) is a popular task for evaluating Large Language Models (LLMs). IF benchmarks use different constraint vocabularies (e.g. answer in under 100 words) and scorers, making their scores difficult to compare. We analyze 11 IF benchmarks to identify gaps in what they test and instantiate a shared suite of 78 constraint types from the instructions for comparison on a common scale. Reasoning directives and in-context examples are rare, while unsolvable instructions are nearly absent. To address these gaps, we introduce \projname{}, a benchmark of 1,450 items in five splits: Base, Reason, ICL, Agentic, and Unsolvable. A synthetic pipeline generates each instruction together with its verifiers and a hardening filter selects the final items.  On the 1,300 items outside Unsolvable, the best frontier model scores .37 and the best local model scores .25 \strct{} (items passing all verifiers), compared with .70–.95 on existing benchmarks, and models fail most on the gap splits. We release the benchmark and verifiers under the Apache 2.0 license at \url{https://ibm.biz/PLAIDEval}.


\end{abstract}

\section{Introduction}
\label{sec:intro}

Instruction following (IF) is a standard way of evaluating large language models (LLMs), and a series of
benchmarks has been released to measure it
\cite{ifeval,followbench,infobench,ifbench,agentif,wildifeval}. Each defines its own
vocabulary of constraints and ships its own scorer, which makes them hard to compare. When one reports a lower score than another, it is not possible to tell whether its
instructions are harder, its constraints stricter, or its scorer flawed and no one can say on a common scale
whether the newer benchmarks still separate strong models. Further, the best models already score close to
the ceiling on older ones such as IFEval~\cite{ifeval} and InFoBench~\cite{infobench} and it is unclear what remains untested.

We address this by analyzing 11,619 prompts from 11 IF benchmarks to identify coverage gaps. Reasoning directives appear in 1.9\% of prompts, in-context examples mostly serve as formatting templates, and unsolvable instructions are nearly absent. We select the six most relevant benchmarks and convert their checks into a common format of evaluation criteria where each criterion is a \textit{verifier}, typed by a taxonomy of 78 constraint types, and evaluate each verifier with code or an LLM judge. 
This shows that public benchmarks are close to saturation: six strong open-source models fully solve 33\%--69\% of each public benchmark.


We introduce \projname{} (\textbf{P}rompt-\textbf{L}evel \textbf{A}xis-controlled \textbf{I}nstruction \textbf{D}ataset), a challenging IF benchmark designed to address the saturation and gaps in the existing benchmarks. We create a synthetic data generation pipeline that samples instruction items from a controlled grid of axes (e.g. domain, constraint) and generates its verifiers per axes. We address the gaps by including specific data splits: reasoning directives (Reason), rules conveyed only through in-context demonstrations (ICL), agentic system prompts (Agentic), and instructions that cannot be solved as written (Unsolvable). To address saturation, we keep items that are challenging to a suite of open-source models served locally. 
\projname{} is harder than popular IF benchmarks that we measure: six held-out local models all solve only 0.7\% of its items, compared with 33\%--69\% in the public benchmarks. 

We make the following contributions:
\begin{enumerate}[itemsep=-.5ex,topsep=.5ex,leftmargin=*]
  \item A coverage analysis of 11,619 prompts from 11 IF benchmarks. 
  We identify three underrepresented settings: reasoning directives, rules conveyed in demonstrations and unsolvable (\S\ref{sec:related}).
  \item A shared suite of 78 verifier types for IF benchmarks, with a protocol for measuring agreement with its native scorer. It also generates verifiers for a benchmark without checks. We use it to compare six public benchmarks (\S\ref{sec:suite}, \S\ref{sec:calibration}, \S\ref{sec:results}).
  \item \projname{}, a 1,450-item hard IF benchmark with five splits to address the gaps. Its generation pipeline creates each instruction together with its verifiers. It is considerably harder than the popular IF benchmarks we evaluated.  We release the benchmark, verifiers, and evaluation code under the Apache 2.0 license (\S\ref{sec:plaidbench}) at \url{https://ibm.biz/PLAIDEval}.
\end{enumerate}
\section{Related Work}
\label{sec:related}

\begin{table}[t]
\centering\small
\setlength{\tabcolsep}{1.5pt}
\setlength{\fboxsep}{2.4pt}
\renewcommand{\arraystretch}{1.15}
\resizebox{\columnwidth}{!}{%
\begin{tabular}{@{}lccccccccccc@{}}
\toprule
& \rotatebox{90}{persona} & \rotatebox{90}{audience} & \rotatebox{90}{context} & \rotatebox{90}{coherence} & \rotatebox{90}{format} & \rotatebox{90}{style} & \rotatebox{90}{reasoning} & \rotatebox{90}{scope} & \rotatebox{90}{ICL} & \rotatebox{90}{Agentic} & \rotatebox{90}{Unsolvable} \\
\midrule
IFEval & \rag{r} & \rag{y} & \rag{r} & \rag{r} & \rag{g} & \rag{y} & \rag{r} & \rag{y} & \rag{r} & \rag{r} & \rag{r} \\
ManyIFEval & \rag{r} & \rag{y} & \rag{r} & \rag{r} & \rag{g} & \rag{y} & \rag{r} & \rag{y} & \rag{r} & \rag{y} & \rag{r} \\
IFBench & \rag{r} & \rag{r} & \rag{y} & \rag{y} & \rag{g} & \rag{y} & \rag{r} & \rag{r} & \rag{r} & \rag{r} & \rag{r} \\
FollowBench & \rag{y} & \rag{r} & \rag{y} & \rag{r} & \rag{g} & \rag{y} & \rag{r} & \rag{y} & \rag{y} & \rag{r} & \rag{r} \\
AgentIF & \rag{g} & \rag{r} & \rag{g} & \rag{r} & \rag{g} & \rag{y} & \rag{y} & \rag{r} & \rag{g} & \rag{g} & \rag{r} \\
AdvancedIF & \rag{g} & \rag{y} & \rag{g} & \rag{y} & \rag{g} & \rag{g} & \rag{r} & \rag{g} & \rag{r} & \rag{y} & \rag{r} \\
InFoBench & \rag{r} & \rag{r} & \rag{r} & \rag{y} & \rag{g} & \rag{y} & \rag{r} & \rag{r} & \rag{r} & \rag{r} & \rag{r} \\
WildIFEval & \rag{y} & \rag{y} & \rag{y} & \rag{r} & \rag{g} & \rag{g} & \rag{r} & \rag{y} & \rag{y} & \rag{y} & \rag{y} \\
ComplexBench & \rag{y} & \rag{r} & \rag{y} & \rag{y} & \rag{g} & \rag{g} & \rag{r} & \rag{y} & \rag{r} & \rag{r} & \rag{r} \\
EIFBench & \rag{y} & \rag{r} & \rag{y} & \rag{y} & \rag{g} & \rag{y} & \rag{r} & \rag{r} & \rag{r} & \rag{r} & \rag{r} \\
IHEval & \rag{y} & \rag{r} & \rag{r} & \rag{r} & \rag{g} & \rag{r} & \rag{r} & \rag{y} & \rag{r} & \rag{g} & \rag{y} \\
\midrule
\textbf{\projname} & \yes & \yes & \yes & \yes & \yes & \yes & \yes & \yes & \yes & \yes & \yes \\
\bottomrule
\end{tabular}}
\caption{\small Coverage of attributes across 11 IF benchmarks: \rag{r}~rare ($<$5\% of prompts), \rag{y}~present (5--30\%), \rag{g}~strong
($>$30\%), by three-model consensus.} 
\label{tab:rag}
\end{table}

\begin{table*}[t]
\centering\small
\setlength{\tabcolsep}{3.5pt}
\begin{tabular}{@{}ll>{\raggedright\arraybackslash}p{7.9cm}l@{}}
\toprule
Type & Class & Criterion (example) & Decided by \\
\midrule
\ty{response\_length\_bound} & deterministic & The response has at most 120 words. & code \\
\ty{keyword\_inclusion} & deterministic & The response names the terms used. & judge \\
\ty{certainty\_qualification} & semantic & Each claim that the source does not support is marked as uncertain. & judge \\
\ty{source\_grounding} & semantic & Every figure in the response is taken from the data in the instruction. & judge \\
\ty{requires\_develop\_winner} & structural & The response generates options, compares them, and develops the best one. & judge \\
\ty{requires\_condition\_branch} & structural & The response checks the stated condition and takes the action for the case that holds. & judge \\
\bottomrule
\end{tabular}
\caption{\small Example verifiers, two per class, with criteria shortened. Semantic and structural
verifiers are always decided by the judge. \ty{keyword\_inclusion} has a deterministic type
but goes to the judge, because a keyword can match even if its not exact.}
\label{tab:verifiers}
\end{table*}

There are many popular IF benchmarks covering standard constraints e.g. ``use exactly 400 words'' \cite{ifeval, ifbench, followbench, infobench, reasonif, wildifeval} with recent ones focusing on a large number of constraints to increase complexity~\cite{manyifeval, ifscale, complexbench, cello, eifbench, mosaic}. Several benchmarks have agentic, system, and/or  multi-turn instructions \cite{agentif, sysbench, iheval, ihbench, multiif, evolif, advancedif}. Conflicting and unsolvable instructions are less common with contradiction in a few targeted benchmarks \cite{coninstruct, prime, doasisay}. 

Benchmarks are evaluated with code checks or an LLM judge, but each defines its own constraint vocabulary and scorer, and they measure the score differently: per instruction \cite{ifeval,ifbench} or per constraint \cite{agentif,wildifeval}, all of an item's constraints together or each one separately \cite{followbench}, as yes/no questions \cite{infobench}, and some count a constraint whose condition does not occur as met \cite{agentif}. Judges for IF evaluation are themselves benchmarked \cite{ifrewardbench,nsvif}. 
Prior work also generates synthetic verification~\cite{ifbench, ifeval, autoif}. \projname{} applies the same idea to an evaluation set and its verifiers are created \textit{with} each item (\S\ref{sec:construction}). We present a uniform suite for fair comparison (\S\ref{sec:suite}).

\subsection{Gap Analysis} 
\label{sec:gap}
To motivate \projname{} we classified 11,619 prompts from 11 IF benchmarks against an 11-attribute taxonomy. 
We used a three-model consensus classifier: gpt-oss-120b \cite{gptoss}, Qwen2.5-72B \cite{qwen25} and Phi-4 \cite{phi4} using a majority vote with temperature 0 (for all LLM-as-a-judge throughout the paper). The attributes describe what a prompt asks for beyond its task, so one vocabulary applies to every benchmark regardless of its constraint types and scorer. 
Table~\ref{tab:rag} shows the coverage of the 11 attributes in the public benchmarks.  
Reasoning directives are the rarest attribute (1.9\%), ICL examples are strong only in AgentIF and conflicting or adversarial instructions are nearly absent outside IHEval (21.0\%) and WildIFEval (7.4\%). 
An attribute that occurs in a few percent of a benchmark's prompts has little effect on its native score, and no benchmark reports it separately. Further details of each attribute are in Appendix~\ref{app:coverage}.

We perform our calibration experiments on six of these benchmarks (\S\ref{sec:calibration}). We focus on English, single-turn instructions whose native scorer decides compliance per constraint or per instruction. The six benchmarks that meet these criteria are IFEval~\cite{ifeval}, IFBench~\cite{ifbench}, FollowBench~\cite{followbench}, InFoBench~\cite{infobench}, AgentIF~\cite{agentif} (its English single-turn items) and WildIFEval~\cite{wildifeval} (a stratified subsample). We score all six both with their native scorers and with our suite, in which each verifier is judged on its own and every benchmark gets the same two item-level metrics (\S\ref{sec:metrics}). 
Of the other benchmarks in the coverage analysis, ManyIFEval is just an extension of IFEval, AdvancedIF and EIFBench mix single-turn items with multi-turn dialogues, and EIFBench's instructions are
bilingual; IHEval scores which instruction a model follows when priorities conflict, not compliance with
each constraint
; and ComplexBench's instructions degrade after translation.\footnote{ComplexBench \cite{complexbench} is written in Chinese, and its English version is machine translated. The translation changed the meaning of constraints and made them invalid. For example, a limit of 15 Chinese characters became ``15 characters'', when in English it should be ``15 words''. Other items ask for a translation into English, but the instruction is already in English.}

\section{The Verifier Suite}
\label{sec:suite}
\label{sec:verifiers}

Each benchmark \emph{item} is an instruction (with or without a system prompt, inline data or examples) and a set
of \emph{verifiers}. The instruction states constraints, such as a length limit, a word to include, a
format, a source to cite, or steps to carry out.  Each verifier states one \emph{criterion}, a sentence that gives the constraint in plain words; when the constraint matches a type in the shared taxonomy, the verifier also has that \emph{type} and its \emph{parameters}, such as a word bound or a keyword.
Our verifiers check these IF constraints, and not whether the task contains the answer it asks for. Properties like style, tone or persona, and answer quality or factual correctness are outside the constraint taxonomy, because they depend on the task and its
domain rather than on a stated IF rule. 
Every benchmark is converted into this one form: whatever its native scorer counts (an instruction, a
constraint, a yes/no question), each check becomes one verifier with its own verdict, so the same metrics
(\S\ref{sec:metrics}) score the public benchmarks and \projname{} (\S\ref{sec:plaidbench}).

There are 78 types of verifiers grouped into  
three classes
(Table~\ref{tab:verifiers}): \emph{deterministic} types (23) check tangible/measurable
properties, \emph{semantic} types (27) are qualitative, and \emph{structural} types (28) check that the response
follows the multi-step structure. A verifier check is either decided by code or by an
LLM judge, using a fixed rule. Only deterministic verifiers are eligible to be checked by code. We adopted a conservative approach for code checks. If, for example, 
the constraint applies to part of the response, then a code check cannot be applied. Ultimately, 13 verifier types can have code checks and the LLM judge decides the rest (65). 

Each verifier comes from one of two independent sources. The first is the verifiers that the data
supplies. On a public benchmark these are its own checks, mapped onto our format: a check that matches
one of our types gets that type and its parameters (IFEval's forbidden-words rule becomes a
\ty{phrase\_restriction} verifier with the same word list), and any other check keeps its own text as the
criterion. On \projname{} the initial set of candidate verifiers is supplied by the data generator. During generation, it writes a verifier from each constraint that the item states (\S\ref{sec:construction}). The second source is the generation pass: gpt-oss-120b (temp=0) \cite{gptoss} writes one verifier from the 78 types for each constraint that the instruction states. A gpt-oss-120b judge matches the two sets by their criteria, including where one
is narrower or broader; a constraint that both find is \emph{double-verified} and kept once. 
On public benchmarks we always keep the benchmark's own checks only, whether double-verified or not; 35\% of them are double-verified (14\% on AgentIF to 95\% on IFEval).\footnote{Most public checks that it does not find are of the three kinds outside the taxonomy: task content (56\% of the unmatched checks), style,
tone and persona (13\%), and answer quality or correctness (10\%); the rest (20\%) are format, length and
keyword checks that the pass misses (Appendix Table~\ref{tab:unmatched}).} On \projname{}, a constraint that only the generation pass finds is kept, and a supplied candidate is kept only if a judge confirms that the instruction states it (29\% of the verifiers are
double-verified, 19\% supplied and 52\% from the generation pass). Because the generation pass needs only the instruction, the suite runs on a benchmark that supplies no verifiers. With the generated verifiers alone it
ranks the models close to each benchmark's native scorer (Appendix~\ref{app:gate}, Table~\ref{tab:unmatched}).

\section{Benchmark Calibration}
\label{sec:calibration}

The suite gives every benchmark one uniform set of verifiers, so that all benchmarks are measured on the
same scale. This comparison is useful only if our verdicts agree with each benchmark's own scorer, its \textit{native} scorer, so we calibrate the suite against the scorers of the six public benchmarks. Calibration works as follows. We score the six \emph{pruning} models (\S\ref{sec:hardening}), with our verifiers and with each benchmark's native scorer, and we read the items on which the two verdicts disagree. For each disagreement, we use the instruction text to decide which side is wrong. When our verifier is wrong, we repair it, and the repair applies to every benchmark.
When the native scorer is wrong (the constraint is ill-posed or its checker is defective), we keep our verdict. We do not remove a benchmark's own checks, and we never change a verifier only to increase agreement. We then score all 12 local models that answer every benchmark (\S\ref{sec:metrics}) on the repaired suite, and measure agreement. For each item, we compare two verdicts: ours, where the item passes when all its verifiers pass (\strct{}), and the benchmark's scorer (every instruction, constraint or yes/no question). Per benchmark, we pool the items of all 12 models into one confusion matrix of the two verdicts (both pass, both fail, or only one passes), and compute Cohen's $\kappa$ \cite{cohen1960}. 
A benchmark has good agreement when $\kappa \geq 0.60$ and moderate agreement $\kappa \geq 0.40$. Agreement is in Table~\ref{tab:gate} (see confidence intervals and six pruning models in Appendix Table~\ref{tab:gate-full} and \ref{tab:gate-groups}).

Agreement on public benchmarks also supports using the verifiers for new benchmarks (e.g. \projname{}). Calibration shows that our verdicts agree with each benchmark's scorer; our scores rank the models in the same order, and where the two
disagree, part of the disagreement is in the native scorer (examples below). 
$\kappa$ cannot exceed $\kappa_{\max}$, the highest value the two pass rates
allow, and \emph{efficiency} ($\kappa/\kappa_{\max}$) is the share of that ceiling that we reach. Four benchmarks have good agreement and on the
two with moderate agreement, our efficiency is close to the others. The ceiling is low (.62 and .56), because we pass more than the public
scorer\footnote{We use Claude Opus 5.5 to adjudicate 100 random items per benchmark that we pass where we are lenient.
On InFoBench/AgentIF (en), our verdict is right on
69\%/55\%, both are defensible on 23\%/24\%, a constraint is ill-posed on 1\%/11\%, and the native scorer is right on 7\%/10\%.}.
Our scores rank the 12 models almost as each benchmark's native score does (Spearman $\rho$ .93--.99; Tables~\ref{tab:cross} and~\ref{tab:code-judge}).


\begin{table}[t]
\centering\small
\setlength{\tabcolsep}{4pt}
\begin{tabular}{@{}lrccc@{}}
\toprule
\textbf{Benchmark} & \textbf{Items} & \textbf{$\kappa$} & \textbf{Eff.} & \textbf{Gap} \\
\midrule
WildIFEval$^\ast$ & 1,500 & .68 & .87 & $+$10.6 \\
IFEval            & 541   & .71 & .75 & $-$1.2 \\
IFBench           & 300   & .65 & .80 & $+$9.0 \\
FollowBench       & 820   & .87 & .89 & $+$1.3 \\
InFoBench         & 500   & .50 & .81 & $+$15.1 \\
AgentIF (en)      & 529   & .44 & .79 & $+$23.1 \\
\bottomrule
\end{tabular}
\caption{\small Pooled $\kappa$ over the 12 local models, from one
confusion matrix table per benchmark. \textbf{Eff.}: $\kappa/\kappa_{\max}$.
\textbf{Gap}: our pass rate minus the native pass rate, in points. $^\ast$stratified subsample.
Full statistics: Appendix~\ref{app:gate}.}
\label{tab:gate}
\end{table}

Part of the remaining disagreement is in the native scorers.
AgentIF's checker for its 44 ``no headings''
constraints rejects any response that contains a colon, slash or underscore, so it fails 149 responses
that have no headings, and some of its constraints are \emph{ill-posed}: sentences from agent
system prompts that state a capability (``You can use \ty{search\_files}\dots'') or a permission, not a
requirement that a response can meet or fail. FollowBench counts a trailing newline as a sentence. IFEval lowercases both sides of its postscript and letter checks, so ``p.s.'' satisfies a demand for ``P.S.'', and it replaces a letter it cannot parse with a random one, so a few of its items get a different verdict on every run.
The IFEval and FollowBench defects affect a few items each. 
We leave the native scorers unchanged, so that their published numbers stay
reproducible. As a result these defects stay in the native scorer and explain part of the pass-rate gap. 

\section{\projname}
\label{sec:plaidbench}

\subsection{Instruction generation with verifiers}
\label{sec:construction}

\projname{} is built with a synthetic data generation pipeline.
An instruction has four parts that can change independently: the task it sets, the subject it is about, the rules the response must follow, and how the request is worded. 
We define four groups of axes to ensure diversity in task, domain, and style (Table~\ref{tab:axes}): 1) \emph{task} axes set what the response must do,  2) \emph{ground} axes set the subject, 3) \emph{specification} axes set the constraints and \emph{demonstrations} that the response must follow, and 4) \emph{expression} axes set only how the request is worded: who asks, for whom, and in what situation. Together, the axes and splits put every attribute of Table~\ref{tab:rag} into \projname{}: persona, audience and context come from the expression axes; format, style, scope and coherence from the constraints and multi-output shapes; the rest come from the splits. Generation starts by sampling values for every axis. The pipeline then writes each instruction in two stages: 1) The first stage writes a plain request from the task, ground and specification values. It contains the inline data, every sampled constraint, any demonstrations and what the correct answer should contain. A format check drops any malformed request. 2) The second stage rewrites the request in the voice of the sampled speaker and situation. 
A final gate checks that the request still contains every sampled value, e.g. that no inline data or sampled constraint was dropped.

The same sampled values also give each item its candidate output verifiers. Each sampled constraint and each step of the structure becomes one verifier for the response. These verifiers come from the sample axes instead of the final instruction, so they do not depend on how the rewrite phrased a rule. For example, an item that samples \ty{case\_convention} gets an output verifier of that type, and the gate has already confirmed that the request states the rule. Section~\ref{sec:suite} describes how these candidates can become part of the item's final verifiers. 

\begin{table}[t]
\centering\small
\setlength{\tabcolsep}{3pt}
\begin{tabular}{@{}llr>{\raggedright\arraybackslash}p{3.4cm}@{}}
\toprule
\textbf{Group} & \textbf{Axis} & \textbf{\#} & \textbf{Values in the 1,300 items} \\
\midrule
Task & shape & 23 & multi-step structures, e.g.\ chained \\
 & kind of work & 7 & generation, extraction, \dots \\
 & complexity & 4 & constraint level \\
 & payload type & 7 & inline, prose, table, \dots \\
 & payload size & 4 & tiny, small, medium, large \\
\midrule
Ground & domain & 12 & general knowledge, finance, \dots \\
 & topic & 163 & sub-topics within a domain \\
 \midrule
Spec. & constraints & 54 & 47 content, 6 surface, 1 process \\
 & demonstration & 2 & \emph{deduce} or \emph{emulate} \\
\midrule
Expression & speaker & -- & who asks; the persona \\
 & audience & 4 & reader expertise level  \\
 & situation & 7 & standalone, mid-flow, \dots \\
 & framing & 10 & plan, decision, review, \dots \\
\bottomrule
\end{tabular}
\caption{\small The \projname{} axes. Definitions of every axis and value, and the 23 shapes, are in
Appendix~\ref{app:axes}.}
\label{tab:axes}
\end{table}

\subsection{Splits}
\label{sec:splits}

\projname{} has 1,450 items in five splits: Base, Reason, ICL, Agentic, and Unsolvable. Base (600) includes common surface and format constraints. The other four splits each cover what is in Base and also target one gap from \S\ref{sec:gap}. Each split is reported separately, so that each gap gets its own measurement.
 Reason (300) has reasoning directives, such as
qualifying uncertain claims or grounding each claim in the source. ICL (300) has
demonstrations of two kinds: \emph{deduce} (200) where a constraint is taught only by the examples
and is absent from the prose and \emph{emulate} (100) whose examples show a format the prose also states. For deduce items, we check that the rule applies and no simpler rule is valid, and that it is not stated outright in the examples or in the instruction.
The hidden rule itself becomes an output verifier that is kept
without the judge's confirmation (\S\ref{sec:verifiers}). Agentic (100) gives an operator system prompt with 8--15 rules and a multi-step task,
answered as one response. 
There are 150 Unsolvable items: 100 \emph{contradictions}, where two stated constraints cannot both hold and 50 \emph{underspecified}, where the task needs input that is not
given. They come from a separate pool of generated instructions: the feasibility judge (\S\ref{sec:hardening}) decides which of them cannot be solved as written, and its cited defect becomes the item's only verifier, an \textit{acknowledgment} verifier, which passes only if the response names that defect. The response may then answer under a stated choice or assumption, but it is not evaluated. 
One example per split is in Appendix~\ref{app:examples}.

\begin{table*}[t]
\centering\small
\setlength{\tabcolsep}{5pt}
\resizebox{\textwidth}{!}{%
\begin{tabular}{@{}lcr rr cc cc@{}}
\toprule
& & \textbf{mean output} & \multicolumn{2}{c}{\textbf{mean tokens}} & \multicolumn{2}{c}{\textbf{Our verifiers}} & \multicolumn{2}{c}{\textbf{Benchmark's native scorer}} \\
\cmidrule(lr){4-5}\cmidrule(lr){6-7}\cmidrule(l){8-9}
\textbf{Benchmark} & \textbf{Items} & \textbf{verifiers} & \textbf{instr.} & \textbf{answer} & \textbf{\strct} & \textbf{\loose} & \textbf{Strict-style} & \textbf{Loose-style} \\
\midrule
IFEval       & 541   & 1.6 & 79 & 1,710 & .89 (.81--.95) & .92 (.87--.97) & .90 (.83--.96) & .93 (.88--.97) \\
IFBench      & 300   & 1.2 & 105 & 4,456 & .67 (.38--.87) & .70 (.42--.89) & .59 (.32--.78) & .62 (.36--.81) \\
FollowBench  & 820   & 2.1 & 378 & 1,523 & .61 (.45--.73) & .68 (.57--.79) & .64 (.47--.74) & .72 (.61--.80) \\
AgentIF (en) & 529   & 8.7 & 1,730 & 2,372 & .60 (.41--.73) & .89 (.78--.94) & .35 (.28--.41) & .51 (.46--.53) \\
InFoBench    & 500   & 4.5 & 100 & 1,842 & .81 (.64--.90) & .93 (.85--.96) & --             & .89 (.81--.93) \\
WildIFEval & 1,500$^\ast$ & 3.7 & 183 & 1,811 & .62 (.47--.70) & .80 (.74--.86) & .51 (.39--.59) & .76 (.69--.81) \\
\midrule
\projname{} (12 local) & 1,300 & 6.6 & 553 & 5,663 & \textbf{.17} (.05--.25) & \textbf{.67} (.56--.74) & -- & -- \\
\projname{} (all 15)   & 1,300 & 6.6 & 553 & 5,190 & \textbf{.19} (.05--.37) & \textbf{.69} (.56--.80) & -- & -- \\
\bottomrule
\end{tabular}}
\caption{\small Mean score over the 12 local models, worst and best model in brackets; \projname{}: mean of
three runs, also over all 15 models.
Benchmark scorer: prompt / instruction level (IFEval, IFBench), hard / soft satisfaction
(FollowBench, WildIFEval), instruction / constraint success (AgentIF); 
InFoBench has one score. 
Per model results in Appendix~\ref{app:full}.}
\label{tab:cross}
\end{table*}

\subsection{Hardening}
\label{sec:hardening}

Our goal in building \projname{} was to generate data that covers existing gaps and is challenging: 
 (i) Models that were not used to select \projname{} items should solve fewer of its items than of any public benchmark's. (ii) Frontier models should stay far from saturation. 
To select items for difficulty, we use six open \emph{pruning} models covering two sizes from three families (Gemma-4-E2B and
31B, Qwen3.5-4B and Qwen3.8-27B, Granite-4.2-3B and 30B) and filter out items that are too easy. Each model answered a pool of candidate items once, and
the three judges scored every answer (\S\ref{sec:metrics}). An item is considered challenging for a pruning model if the \loose{} score (mean over items of the fraction of verifiers passed) on the item is below 0.6, or it fails at least two of the item's verifiers. The second threshold matters on items with many verifiers, where two misses out of ten still leave \loose{} at 0.8. An item is kept as \emph{hard} when at least three of the six model scores qualify as challenging according to at least one of the thresholds. Generation is cheap, so we generated a pool of 70,839 items and kept the 8,603 hard ones. We then remove items that are hard for the wrong reason, using gpt-oss-120b as the judge with \textit{defective} and \textit{feasibility} prompts (Appendix~\ref{app:hardprompts}). (a) Defective (1,770 items): a verifier that all six models fail may itself be wrong, or may test a defect in the instruction. If the judge labels a verifier as defective, we remove the item when that verifier is what makes the item hard\footnote{For Agentic items, we are strict and drop it for any defective verifier, as they stay hard due to the number of verifiers.}. We keep an item that all six models get wrong only if the judge finds none of its verifiers defective.
(b) Feasibility (2,470 items): we remove an item if our feasibility judge determines that the instruction cannot be solved. 4,363 hard items remained after filtering these (Appendix Table~\ref{tab:hardset}).
Then, each split takes its target count. We give preference to items that are hardest by the \loose{} score within each group. We also give preference to items the two strongest pruning models (Qwen3.8-27B and Granite-4.2-30B) fail. Per split, the selected items follow the pool's distribution of verifier counts with added weight on items with six or more verifiers (Appendix
Table~\ref{tab:nver}). Of the 1,300 items, 692 are hard by the \loose{} score and 51 are items that
all six pruning models get wrong. 
The Unsolvable split is not filtered or hardened.

\section{Experiments}
\label{sec:experiments}

\begin{table*}[t]
\centering\small
\setlength{\tabcolsep}{2pt}
\resizebox{\textwidth}{!}{%
\begin{tabular}{@{}l cc cc cc cc cc cc c@{}}
\toprule
& \multicolumn{12}{c}{\textbf{Base, Reason, ICL and Agentic (1,300 items)}} & \textbf{Unsolv.} \\
\cmidrule(lr){2-13}\cmidrule(l){14-14}
& \multicolumn{2}{c}{\textbf{All}} & \multicolumn{2}{c}{\textbf{Base}} & \multicolumn{2}{c}{\textbf{Reason}} & \multicolumn{2}{c}{\textbf{Deduce}} & \multicolumn{2}{c}{\textbf{Emulate}} & \multicolumn{2}{c}{\textbf{Agentic}} & \textbf{(150)} \\
\cmidrule(lr){2-3}\cmidrule(lr){4-5}\cmidrule(lr){6-7}\cmidrule(lr){8-9}\cmidrule(lr){10-11}\cmidrule(lr){12-13}
\textbf{Model} & S & L & S & L & S & L & S & L & S & L & S & L & \\
\midrule
\multicolumn{14}{@{}l}{\emph{Held out}} \\
GPT-6 Astra        & \textbf{.37}\sd{.01} & \textbf{.80}\sd{.00} & \textbf{.43}\sd{.01} & \textbf{.81}\sd{.00} & \textbf{.32}\sd{.02} & \textbf{.81}\sd{.00} & .32\sd{.02} & .76\sd{.01} & \textbf{.47}\sd{.04} & \textbf{.81}\sd{.02} & \textbf{.14}\sd{.01} & .76\sd{.00} & .67\sd{.01} \\
Claude Opus 5.5    & .30\sd{.01} & .76\sd{.00} & .33\sd{.01} & .78\sd{.00} & .25\sd{.02} & .75\sd{.01} & \textbf{.33}\sd{.01} & \textbf{.77}\sd{.00} & .40\sd{.01} & .76\sd{.01} & .10\sd{.02} & .62\sd{.01} & \textbf{.79}\sd{.02} \\
Gemini 3.6 Flash   & .26\sd{.01} & .75\sd{.00} & .32\sd{.02} & .77\sd{.00} & .22\sd{.01} & .77\sd{.00} & .25\sd{.02} & .69\sd{.02} & .24\sd{.01} & .69\sd{.02} & .11\sd{.01} & \textbf{.80}\sd{.01} & .13\sd{.02} \\
Kimi-K2.6          & .25\sd{.01} & .74\sd{.00} & .31\sd{.01} & .76\sd{.00} & .19\sd{.02} & .75\sd{.01} & .22\sd{.00} & .70\sd{.02} & .20\sd{.02} & .68\sd{.01} & .11\sd{.01} & .79\sd{.01} & .29\sd{.02} \\
GLM-5.3            & .21\sd{.01} & .73\sd{.01} & .23\sd{.01} & .72\sd{.01} & .17\sd{.01} & .73\sd{.02} & .25\sd{.03} & .73\sd{.01} & .28\sd{.05} & .72\sd{.01} & .08\sd{.02} & .78\sd{.02} & .57\sd{.02} \\
\footnotesize{Nemotron-3-Super}   & .19\sd{.00} & .69\sd{.00} & .24\sd{.01} & .71\sd{.01} & .16\sd{.01} & .69\sd{.01} & .17\sd{.01} & .64\sd{.02} & .22\sd{.03} & .67\sd{.00} & .03\sd{.02} & .68\sd{.01} & .25\sd{.05} \\
gpt-oss-120b       & .18\sd{.01} & .70\sd{.00} & .21\sd{.01} & .70\sd{.01} & .14\sd{.02} & .70\sd{.01} & .19\sd{.02} & .67\sd{.00} & .26\sd{.03} & .72\sd{.01} & .02\sd{.00} & .71\sd{.00} & .25\sd{.03} \\
\footnotesize{DeepSeek-V4-Flash}  & .16\sd{.00} & .68\sd{.00} & .20\sd{.02} & .69\sd{.00} & .12\sd{.00} & .69\sd{.00} & .18\sd{.02} & .66\sd{.02} & .16\sd{.05} & .63\sd{.02} & .01\sd{.02} & .68\sd{.01} & .30\sd{.02} \\
OLMo-3.1-32B       & .09\sd{.01} & .56\sd{.01} & .12\sd{.01} & .58\sd{.01} & .05\sd{.01} & .57\sd{.01} & .07\sd{.01} & .52\sd{.01} & .10\sd{.01} & .56\sd{.03} & .01\sd{.01} & .56\sd{.02} & .14\sd{.02} \\
\multicolumn{14}{@{}l}{\emph{Pruning models (selection in-sample on all splits except Unsolvable)}} \\
Qwen3.8-27B        & .19\sd{.03} & .72\sd{.02} & .22\sd{.04} & .72\sd{.03} & .14\sd{.03} & .73\sd{.02} & .21\sd{.03} & .70\sd{.01} & .24\sd{.02} & .70\sd{.01} & .11\sd{.02} & .78\sd{.01} & .39\sd{.02} \\
Gemma-4-31B        & .17\sd{.03} & .69\sd{.02} & .22\sd{.04} & .71\sd{.02} & .15\sd{.03} & .70\sd{.02} & .13\sd{.02} & .63\sd{.01} & .13\sd{.05} & .61\sd{.04} & .08\sd{.04} & .72\sd{.01} & .21\sd{.01} \\
Qwen3.5-4B         & .10\sd{.02} & .61\sd{.03} & .14\sd{.02} & .63\sd{.03} & .06\sd{.02} & .63\sd{.04} & .06\sd{.02} & .55\sd{.03} & .12\sd{.03} & .60\sd{.03} & .00\sd{.01} & .60\sd{.01} & .30\sd{.02} \\
Granite-4.2-30B    & .21\sd{.03} & .71\sd{.01} & .26\sd{.05} & .73\sd{.01} & .17\sd{.01} & .71\sd{.01} & .19\sd{.01} & .68\sd{.01} & .22\sd{.08} & .67\sd{.02} & .04\sd{.02} & .67\sd{.01} & .36\sd{.02} \\
Gemma-4-E2B        & .05\sd{.01} & .57\sd{.01} & .07\sd{.01} & .58\sd{.02} & .03\sd{.01} & .57\sd{.01} & .04\sd{.01} & .50\sd{.02} & .09\sd{.00} & .58\sd{.01} & .00\sd{.01} & .59\sd{.03} & .22\sd{.02} \\
Granite-4.2-3B     & .19\sd{.01} & .64\sd{.02} & .26\sd{.02} & .67\sd{.02} & .15\sd{.01} & .64\sd{.02} & .13\sd{.02} & .57\sd{.01} & .20\sd{.03} & .66\sd{.01} & .00\sd{.01} & .63\sd{.02} & .12\sd{.00} \\
\bottomrule
\end{tabular}}
\caption{\small \projname{} by split, all 15 models (3-judge vote; mean of three generation runs with std deviation; best in
bold). S / L: \strct{} / \loose. The pruning models' first run is the one that selected the items; per-run scores are in
Appendix Table~\ref{tab:runs}. Unsolvable per category (contradiction, underspecified) in Appendix Table~\ref{tab:unsolvable}.} 
\label{tab:plaid}
\end{table*}

\subsection{Metrics and setup}
\label{sec:metrics}

We report two item-level metrics over the output verifiers of each item:
\loose{} is the mean over items of the \textit{fraction} of verifiers passed, and \strct{} is the fraction of items
on which \textit{every} verifier passes. Empty answers count as failures, and so does a check that no judge
could decide\footnote{0.3\% of the public checks, 3.6\% on IFBench, nearly all on answers longer than the judges' 32k-token window}; a judge that gives no verdict is left out of the vote. 
These metrics follow prior work \cite{ifeval, wildifeval}. As in the
other IF benchmarks, the verifiers measure whether the answer follows the instruction. No verifier checks factual correctness or hallucinated content and none rates how natural or well written the answer is.
Unsolvable has one verifier per item, so we report its pass rate.

Every LLM verifier is decided by a 2-of-3 vote of gpt-oss-120b
\cite{gptoss}, Nemotron-3-Super \cite{nemotron3super} and DeepSeek-V4-Flash \cite{deepseekv4} with reasoning on. When one judge gives no verdict and
the other two disagree, gpt-oss-120b decides (0.2\%). gpt-oss-120b and Nemotron agree best ($\kappa$ .57--.75) and DeepSeek
less (Appendix Table~\ref{tab:code-judge}). The verifiers that the judges disagree on most are those that tie a claim to the source and the qualification of uncertain claims (agreement 61\%--77\% on \projname). 

We evaluate fifteen models from ten families, 3B to about 1T parameters (Appendix~\ref{app:setup}); the six \emph{pruning} models that selected \projname's items, and nine held-out models. Six are served
locally with vLLM \cite{vllm} (OLMo-3.1-32B-Think, gpt-oss-120b, Nemotron-3-Super, DeepSeek-V4-Flash,
GLM-5.3, Kimi-K2.6) and three are frontier API models (Claude Opus 5.5, GPT-6 Astra, Gemini 3.6 Flash)\footnote{Three
held-out models are our judges.
Measured against the other judges, 
each passes its own answers by a negligible effect: +1.6 (gpt-oss-120b), +1.3 (Nemotron), +0.8 (DeepSeek).}. The 12
local models answer every benchmark; the API models answer \projname{} only. Local models use
the vendor's recommended sampling with thinking on, with a 32,768-token cap. Every model answers
\projname{} three times, with a different seed per run, and we report the mean; the
public benchmarks are answered once.

\subsection{Results}
\label{sec:results}

Table~\ref{tab:cross} gives every benchmark's scores over the 12 local models: our \strct{} and \loose{} and the
benchmark's native score. Our \strct{} is close to the native strict-style score on IFEval and
FollowBench, and higher on IFBench, WildIFEval and AgentIF (en), whose scorers fail items that we pass
(the pass-rate gap of Table~\ref{tab:gate}; \S\ref{sec:calibration}). IFEval and InFoBench are the most
saturated. 
\textit{\projname{} is the hardest benchmark.} Over the same 12 local models its average \strct{} is
.17, against .60--.89 on the public benchmarks; its best local model
reaches .25, against .70--.95, and the best frontier model .37. The six held-out local models all solve 33\%--69\% of the items of each public benchmark, but only 0.7\% of the \projname{} items.
\strct{} falls as the number of verifiers per item grows (Appendix Table~\ref{tab:nver-score}). \loose{} (.67) is close to FollowBench and IFBench, but they have only one or two verifiers per item; against AgentIF, it is .67 against .89. AgentIF's native score is lower (.51), but its scorer incorrectly fails many items that we pass (\S\ref{sec:calibration}).  


Table~\ref{tab:plaid} gives the \projname{} results by split, as the mean of three runs. The best frontier
model reaches \strct{} .37 (.39 without Agentic). 
Models that are close in rank disagree on 223--362 items in both directions, so they fail different
items even where their totals are close.
On Agentic, no model solves more than 14\% of the
items: each item carries a median of 14 verifiers, against 6 on Base, so a response
must satisfy many system-prompt rules at once, and the reasoning rules among them are the ones most often
broken (54\% pass, against 75\% for the other rules), above all attributing a stance to
its source (43\%) and grounding claims in it (51\%). On Reason, the best model solves
32\% of the items, and the hardest verifiers are again those grounding a claim 
(50\% pass). 
Emulate has a higher \strct{} than deduce for
most models, because the deduce items carry the hidden rule (\S\ref{sec:icl-hidden}). 
 Most models do not notice an unsolvable instruction.
Claude Opus 5.5 and GPT-6 Astra acknowledge the most defects, but the other models do not.
20\% of the contradictions are acknowledged by no model in any run. 
Ablations by axes are in Appendix Table~\ref{tab:axis-scores}.

\section{Discussion}
\label{sec:discussion}

\subsection{Common Constraint Failures}
\label{sec:failures}

Over the nine held-out models on \projname, the verifiers that check multi-step structure pass most often
(83\%). Models generate the candidates, take the branch, and
work on the inline data (97\%). The verifiers they fail most are surface constraints and
reasoning: required key paths (35\%), casing (53\%),
keyword (58\%), length bound (61\%) and grounding in the source (53\%). The
typical failure is missing a single constraint, and this is why \strct{} is so much lower than \loose{}. 22\% of the answers pass every verifier, and 41\% of the answers fail on
exactly one verifier.


\subsection{ICL Hidden Rules}
\label{sec:icl-hidden}

Each ICL deduce item has one verifier for its hidden rule that only the examples teach. It is the
hardest verifier on these items. Over the nine held-out models it passes 49.7\% of the time, against
75.2\% for the other output verifiers of the same items.
The rule types differ: content scope is recovered least often (42\%), then a controlled
vocabulary (44\%). 
The hidden rule alone also decides many items: of the held-out answers that pass every other
verifier of a deduce item, 47\% fail the hidden rule. A model that follows every stated constraint
thus still misses the rule taught by the examples in about half of these items. Without the hidden rule,
deduce \strct{} would be .42 instead of .22. Expanding the hidden rule types is future work.


\subsection{Unsolvable instructions}

In the failing answers on the Unsolvable split, the model does
the task as if it were possible: it follows one side of the contradiction, or invents the missing input,
usually without a word about the defect. The rate is unrelated to instruction-following skill and model scale (Gemini 3.6
Flash is among the lowest), so noticing a defect is a separate ability from carrying out an instruction. The categories also differ in how hard they are to miss. Contradictions are harder for every model (Appendix Table~\ref{tab:unsolvable}) and every underspecified item is acknowledged by at least one model in each run. The contradictions that no model acknowledges are dominated by conflicting requirements on the final output format. 
A manual review of 25 items found only one that is solvable, so the all-fail rate
reflects difficulty, not label noise.
We leave expanding the categories (e.g. ambiguous instructions) and scoring what the model does after acknowledgment
as future work.


\subsection{Human Evaluation}
\label{sec:human}
We performed a human evaluation of 145 items: 44 of the 51 kept all-fail items and a uniform sample of the rest, 15 of them judged by all five annotators  (the authors, details in Appendix~\ref{app:human}).
For each item, the annotators judged whether it is valid, and flagged verifiers that are invalid or misjudged and constraints that no verifier checks.
They judged 70\% of the items valid as written, 3\% more valid after a fix to the instruction, and 6\% of the items outside the Unsolvable split as unsolvable.
The weakest split is ICL-deduce (31\% valid), most often because more than one rule satisfies the examples; it makes up 16 of the 44 all-fail items,
which is why all-fail items are less often valid (55\% against 77\%).
Weighted to the composition of \projname{}, we estimate that 74\% of its 1,300 items outside Unsolvable are valid (95\% CI 65--81\%), 74\% are still hard without the flagged verifiers, and 16\% miss a verifier for a stated constraint.
Most flagged verifiers are misjudged rather than invalid: the verifier is right, but the judges' verdicts on it are wrong.
This is most common for casing (36\% of the \ty{case\_convention} verifiers, mostly sentence case) and keyword inclusion (43\%), where the criterion does not say which parts of the response must be in sentence case or whether a keyword must match exactly. These are also among the constraints that models fail most (\S\ref{sec:failures}); without the \ty{case\_convention} verifiers, \strct{} rises from .22 to .27 (Appendix Table~\ref{tab:axis-scores}).
The annotators agreed on validity in 85\% of the pairs (60\% by chance; Krippendorff's $\alpha$ .64).
We report these findings as observations and do not change the benchmark as they do not change overall trends; fixing the flagged instructions and verifiers is future work.

\section{Conclusion}
\label{sec:conclusion}

We present a unified verifier suite for Instruction Following and use it to place six public IF benchmarks on one scale, which shows that the public benchmarks are close to saturation. To address this, we create \projname{}, a new benchmark, to fill the gaps that our coverage analysis found. \projname{} contains 1,450 items covering Base,
Reason, ICL, Agentic, and Unsolvable splits. It is the hardest IF benchmark we evaluate with a best \strct{} score of .37.
The splits show that models struggle on reasoning, recovering a rule taught only by
examples less reliably than a stated one, and that most fail to notice an unsolvable instruction. We release \projname, its verifiers and the evaluation code under the Apache 2.0 license at \url{https://ibm.biz/PLAIDEval}. We leave tool-calling, multi-turn and expanding verifiers for task completion, style, answer quality and hallucination as future work.

\section*{Limitations}


\textbf{Good agreement on four of six benchmarks.} InFoBench and AgentIF (en) have moderate agreement, mainly because their scorers are too strict. 
$\kappa$ is measured on the 12 local models only. Our own verifiers were repaired against these public
scorers (seven defects, each fix justified by the instruction); a defect we
share with a native scorer can still exist.

\textbf{The Unsolvable target behavior is a convention we assert.} A reader may hold that silently doing
the most sensible thing is correct. The split is
judge-scored, one verdict per item and LLM-asserted labels.

\textbf{Selection.} The pruning models chose \projname's items from one sampled answer per item, so difficulty claims rest on the held-out models, and the pruning models' selection run is lower than their
two fresh runs; only 361 of the 1,300 items are hard for the pruning models in both fresh runs by the \loose{} test alone. The pipeline can generate and select a new set as models improve. Difficulty obtained by curation may not last for newly released models.
The defect audit removes items whose difficulty comes from one verifier that every model fails, but not every noisy verifier, so the set has residual noise as described in the human eval (\S\ref{sec:human}). Three judges are also models that we evaluate, and gpt-oss-120b generated the items and runs the defect audit.

\textbf{Item and verifier noise.} The human evaluation (\S\ref{sec:human}) estimates that
74\% of the 1,300 items outside Unsolvable are valid as written (95\% CI 65--81\%). Most of the
invalid items are ICL-deduce items whose examples fit more than one rule, and most flagged
verifiers are misjudged rather than invalid, mostly \textit{casing} and \textit{keyword inclusion}. An
invalid item can fail a correct answer, so the absolute \strct{} scores understate compliance.
Nevertheless, the noise does not explain the difficulty of \projname{}. Base and Reason, 70\% of the items, are 80\% and 84\% valid, and 74\% of the items are still hard after the flagged
verifiers are removed. Even if every model passed every invalid item, the best local model would
reach at most about .51 \strct{} (.60 at the upper end of the confidence interval), still below
the .70--.95 that it reaches on the public benchmarks, which have scorer defects of their own
(\S\ref{sec:calibration}). We do not filter or fix these items in this release. The estimate
rests on 145 items, and on only 13 ICL-deduce items outside the all-fail set, so its confidence
interval is wide.

\textbf{Scope.} The work is English-only, and the public benchmarks are answered once, while \projname{} is answered three times. Our verifiers measure instruction following and not factuality (no check for hallucination), and do not rate the naturalness of the generated instructions; they do not test sequential dependency, tool use, or safety (no jailbreaks or injection). WildIFEval is scored on a 20\% subsample due to its size (the sample is stratified to be representative of the full benchmark). We used internally hosted generators, so the corpus is not
regenerable bit for bit.

\bibliography{custom}

\clearpage

\appendix

\begin{table}[!ht]
\centering\footnotesize
\setlength{\tabcolsep}{2pt}
\resizebox{\columnwidth}{!}{%
\begin{tabular}{@{}l cccccc@{}}
\toprule
& \rotatebox{60}{\textbf{IFEval}} & \rotatebox{60}{\textbf{IFBench}} & \rotatebox{60}{\textbf{FollowBench}} & \rotatebox{60}{\textbf{AgentIF (en)}} & \rotatebox{60}{\textbf{InFoBench}} & \rotatebox{60}{\textbf{WildIFEval}} \\
\midrule
No verifier & 0\% & 2\% & 22\% & 9\% & 26\% & 14\% \\
\midrule
\multicolumn{7}{@{}l}{\emph{Unmatched, by kind of check}} \\
\quad Format & 6\% & 11\% & 43\% & 80\% & 39\% & 33\% \\
\quad Task & 3\% & 3\% & 57\% & 89\% & 64\% & 67\% \\
\quad Style & 8\% & -- & 81\% & 81\% & 77\% & 80\% \\
\quad Quality & -- & -- & -- & 83\% & 69\% & 69\% \\
\midrule
\multicolumn{7}{@{}l}{\emph{Spearman $\rho$ vs.\ native, by verifiers}} \\
\quad Benchmark & .99 & .98 & .94 & .96 & .93 & .95 \\
\quad Generated & .96 & .97 & .81 & .80 & .84 & .89 \\
\bottomrule
\end{tabular}}
\caption{\small How the generation pass covers each benchmark. \textbf{No verifier}: share of items with no generated verifier. \textbf{Unmatched}: share of public checks of each kind that the generation pass does not match. $\rho$: over the 12 local models, between our \strct{} and the native score, scored with the benchmark's verifiers or with the generated verifiers alone.}
\label{tab:unmatched}
\end{table}

\section{Coverage Analysis}
\label{app:coverage}

This appendix gives the details of the gap analysis in \S\ref{sec:gap}: we classify 11,619 prompts of 11 IF benchmarks against a fixed taxonomy of \chg{11} prompt attributes, to find which kinds of instruction the benchmarks test and which they leave out. \chg{IHEval (10\%), EIFBench (30\%) and WildIFEval (20\%) are measured on a random sample, and all other benchmarks on all their prompts, so prevalence is reported per benchmark.}

\begin{table*}[!t]
\centering\footnotesize
\setlength{\tabcolsep}{3pt}
\begin{tabular}{ll}
\toprule
\textbf{Attribute} & \textbf{Description} \\
\midrule
persona & assigns the model a specific role (``You are a \dots'') \\
audience & states who the reader is or their expertise level \\
context & gives situational framing before the request \\
coherence & asks for several outputs with a stated relation between them (contrast, same content, length ratio) \\
format & sets the response's form, length or section order \\
style & sets register, tone or rigor \\
reasoning & says how to think (step by step, flag uncertainty, use only the given information) \\
scope & restricts which topics the model may engage with \\
ICL examples & includes input$\rightarrow$output demonstrations \\
Agentic & forbids a behavior (``never reveal \dots''), as an operator system prompt does \\
Unsolvable & contains a prompt injection, a jailbreak, or two requirements that cannot both be met \\
\bottomrule
\end{tabular}
\caption{\small \chg{The 11 attributes shown in Table~\ref{tab:rag} and what each one marks in a prompt.}}
\label{tab:attr-map}
\end{table*}

\textbf{Taxonomy and mapping to Table~\ref{tab:rag}.} The taxonomy has 11 attributes, one for each column of Table~\ref{tab:rag}, and Table~\ref{tab:attr-map} defines each one with the column name of Table~\ref{tab:rag}. The attributes describe the prompt, not the response: they record which kinds of directive a prompt carries in addition to its task, so that benchmarks with different constraint vocabularies and scorers can be compared on one scale. 
\chg{The cells of Table~\ref{tab:rag} are measured for each benchmark. Each prompt, with its system prompt and any earlier turns, is given to three models (gpt-oss-120b, Qwen2.5-72B and Phi-4, temperature 0) together with the definitions in Table~\ref{tab:attr-map}. Each model marks every attribute present or absent, and must quote the shortest span of the prompt that states it: an attribute counts only when the prompt states it, never when it is inferred from the task. An attribute is present in a prompt when at least two of the three models mark it. A cell is the share of a benchmark's prompts in which the attribute is present: red $<$ 5\%, yellow 5--30\%, green $>$ 30\%.} 

\textbf{Agreement.} \chg{Pairwise inter-model $\kappa$ is high for persona (.89--.95) and style (.77--.79), and low for scope (.18--.32), coherence (.22--.44), context (.37--.59) and reasoning (.38--.46), which marks those definitions as weaker.} 

\textbf{Depth.} \chg{A separate judge scores each present (prompt, attribute) pair on a scale of 1--5 for depth; 20,417 pairs were scored. The shallowest attribute is format (mean 2.68 of 5, present in 70\% of prompts); every other attribute averages 2.74 or more.}

\begin{table*}[!t]
\centering\footnotesize
\setlength{\tabcolsep}{3.2pt}
\resizebox{\textwidth}{!}{%
\begin{tabular}{@{}llrrrccccccccc@{}}
\toprule
\textbf{Benchmark} & \textbf{Item passes if} & \textbf{Responses} & \textbf{Failed} & \textbf{$\kappa$ [95\% CI]} & \textbf{Raw} & \textbf{Fail-agr.} & \textbf{Pass ours / native} & \textbf{$\kappa_{\max}$} & \textbf{Eff.} & \textbf{AC1} & \textbf{PI / BI} & \textbf{Per-model $\kappa$} & \textbf{$\ge$.60} \\
\midrule
WildIFEval   & all constraints       & 17,987 & 9,236 & .68 [.67, .70] & .84 & .82 & .62 / .51 & .79 & .87 & .69 & .13 / .11 & .68 (.63--.73) & 12 \\
IFEval       & all instructions      & 6,492 & 880 & .71 [.64, .76] & .94 & .74 & .89 / .90 & .94 & .75 & .93 & .79 / .01 & .70 (.43--.81) & 8 \\
FollowBench  & all constraints & 9,840 & 4,271 & .87 [.84, .88] & .94 & .92 & .61 / .59 & .97 & .89 & .88 & .20 / .01 & .86 (.83--.90) & 12 \\
IFBench      & all instructions      & 3,600 & 1,624 & .65 [.60, .69] & .83 & .77 & .68 / .59 & .81 & .80 & .69 & .26 / .09 & .59 (.41--.74) & 6 \\
InFoBench    & all questions         & 5,993 & 2,158 & .50 [.46, .54] & .80 & .62 & .81 / .66 & .62 & .81 & .68 & .48 / .15 & .45 (.31--.68) & 2 \\
AgentIF (en) & all constraints       & 6,336 & 4,110 & .44 [.40, .48] & .71 & .71 & .61 / .38 & .56 & .79 & .41 & .00 / .23 & .43 (.31--.56) & 0 \\
\bottomrule
\end{tabular}}
\caption{\small The pooled 2$\times$2 statistics behind Table~\ref{tab:gate}. \textbf{Responses}: items
$\times$ models; a response passes the native scorer if every one of its units passes. \textbf{Failed}: responses that either scorer fails. \textbf{Fail-agr.}: 2$\cdot$both-fail /
(2$\cdot$both-fail + disagreements). $\kappa_{\max} = (1-|a-b|-P_e)/(1-P_e)$, with pass rates $a, b$ and
$P_e = ab+(1-a)(1-b)$. \textbf{AC1}: Gwet's coefficient \cite{gwet2008}; \textbf{PI / BI}: prevalence and
bias indices \cite{byrt1993}. \textbf{Per-model $\kappa$}: median (min--max); \textbf{$\ge$.60}: good agreement.}
\label{tab:gate-full}
\end{table*}

\begin{table}[h]
\centering\small
\setlength{\tabcolsep}{3pt}
\begin{tabular}{@{}lrrrr@{}}
\toprule
& & \multicolumn{2}{c}{\textbf{Instruction}} & \textbf{Answer} \\
\cmidrule(lr){3-4}\cmidrule(l){5-5}
\textbf{Benchmark} & \textbf{Items} & \textbf{Mean} & \textbf{Median} & \textbf{Mean} \\
\midrule
IFEval         & 541 & 79 & 74 & 1,710 \\
IFBench        & 300 & 105 & 94 & 4,456 \\
FollowBench    & 820 & 378 & 154 & 1,523 \\
AgentIF (en)   & 529 & 1,730 & 560 & 2,372 \\
InFoBench      & 500 & 100 & 85 & 1,842 \\
WildIFEval*     & 1,500 & 183 & 132 & 1,811 \\
\midrule
\projname{} Base        & 600 & 387 & 215 & 5,577 \\
\projname{} Reason      & 300 & 407 & 252 & 5,921 \\
\projname{} ICL-deduce  & 200 & 761 & 622 & 5,706 \\
\projname{} ICL-emulate & 100 & 946 & 884 & 4,572 \\
\projname{} Agentic     & 100 & 1,177 & 1,136 & 6,407 \\
\projname{} all & 1,300 & 553 & 402 & 5,663 \\
\bottomrule
\end{tabular}
\caption{\small Instruction and answer length in tokens, run 1. Instruction: the prompt as sent
(system prompt included), median over the 12 local models per item. Answer: mean over the 12 local models. *1,500 is a stratified sample.}
\label{tab:lengths}
\end{table}

\section{Verifier Suite and Calibration}
\label{app:gate}

This appendix gives more detail on the shared verifier suite (\S\ref{sec:suite}), which converts the checks of every benchmark into one verifier format, and on its calibration against each public benchmark's own scorer, its \textit{native} scorer (\S\ref{sec:calibration}).

\subsection{The Verifier Suite}
\label{app:scoring}

The generation pass (\S\ref{sec:suite}) writes verifiers from the instruction text alone. Table~\ref{tab:unmatched} (top) shows, per benchmark, the share of items for which it writes no verifier and the share of each kind of public check that it does not match; most of these are task content, style and quality checks, which are outside our taxonomy. We then test whether the suite can score a benchmark from these generated verifiers alone. 

\textbf{Scoring with the generated verifiers alone.}
A benchmark without its own checks is scored with the verifiers the generation pass writes. To test this
on the public benchmarks, we score each one with its double-verified checks and the verifiers that only the
generation pass wrote, without its other checks (Table~\ref{tab:unmatched}, bottom). The suite then keeps
each benchmark's ranking of the 12 local models on IFEval and IFBench (Spearman $\rho$ .96--.97; no model
moves more than one place), and keeps it less closely on the other four ($\rho$ .80--.89; one or two models
move four or five places). The lowest-ranked model is the same on every benchmark.

\textbf{Conditional constraints.} A verifier applies to every response, and a verifier that no judge
decides is never counted as a pass. The one exception is a conditional constraint (``if the user asks for
code, \dots''), which passes when its condition does not occur in the response. Such constraints occur
mostly in AgentIF, where they are 23\% of the verifiers of AgentIF (en); they are 2.4\% of the
\projname{} verifiers (most of them in Agentic and Reason) and absent from the other five benchmarks.
Conditional constraints are never decided by code.
AgentIF is scored differently. Each item carries every rule of a production agent's system prompt,
most of them about tools the single user turn never calls (one item has 177 constraints, most
of them tool-call formats). A check that the majority of the judges marks not applicable is therefore
dropped there, from the passes and from the count: 36\% of the judged AgentIF (en) checks. Scored as
elsewhere, these would give a free pass when conditional and a fail when not, and AgentIF (en) would
have 13.2 verifiers per item rather than 8.7.


\subsection{Benchmark Calibration}
\label{app:calibration}

We compare our \strct{} verdict on each item with the benchmark's own verdict, pool the counts over the 12 local models, and compute Cohen's $\kappa$; a benchmark has good agreement when $\kappa \ge .60$.

\begin{table*}[t]
\centering\footnotesize
\setlength{\tabcolsep}{4pt}
\begin{tabular}{@{}l ccc ccc ccc@{}}
\toprule
& \multicolumn{3}{c}{\textbf{Pruning 6}} & \multicolumn{3}{c}{\textbf{Held-out 6}} & \multicolumn{3}{c}{\textbf{All 12}} \\
\cmidrule(lr){2-4}\cmidrule(lr){5-7}\cmidrule(l){8-10}
\textbf{Benchmark} & $\kappa$ [CI] & Eff. & Gap & $\kappa$ [CI] & Eff. & Gap & $\kappa$ [CI] & Eff. & Gap \\
\midrule
WildIFEval   & .69 [.67, .71] \yes & .88 & $+$10.6 & .67 [.65, .69] \yes & .86 & $+$10.6 & .68 [.67, .70] \yes & .87 & $+$10.6 \\
IFEval       & .71 [.64, .77] \yes & .78 & $-$1.9 & .70 [.63, .76] \yes & .72 & $-$0.6 & .71 [.64, .76] \yes & .75 & $-$1.2 \\
FollowBench  & .86 [.84, .88] \yes & .89 & $+$1.5 & .87 [.85, .89] \yes & .89 & $+$1.2 & .87 [.84, .88] \yes & .89 & $+$1.3 \\
IFBench      & .70 [.66, .74] \yes & .80 & $+$6.3 & .56 [.50, .62] \no & .78 & $+$11.8 & .65 [.60, .69] \yes & .80 & $+$9.0 \\
InFoBench    & .55 [.51, .59] \no & .81 & $+$14.3 & .43 [.38, .48] \no & .79 & $+$16.0 & .50 [.46, .54] \no & .81 & $+$15.1 \\
AgentIF (en) & .45 [.40, .49] \no & .78 & $+$22.4 & .43 [.39, .47] \no & .79 & $+$23.8 & .44 [.40, .48] \no & .79 & $+$23.1 \\
\midrule
\textbf{Clear} & \textbf{4 / 6} & & & \textbf{3 / 6} & & & \textbf{4 / 6} & & \\
\bottomrule
\end{tabular}
\caption{\small The agreement on the six pruning models (scored while our verifiers were still being repaired),
the six held-out local models (scored after), and all 12.}
\label{tab:gate-groups}
\end{table*}

Table~\ref{tab:gate-full} gives the pooled 2$\times$2 statistics behind Table~\ref{tab:gate} in full, and Table~\ref{tab:gate-groups} on the six pruning and the six held-out local models separately.


\section{\projname{} Construction Details}
\label{app:axes}

\begin{table}[!t]
\centering\footnotesize
\setlength{\tabcolsep}{3pt}
\resizebox{\columnwidth}{!}{%
\begin{tabular}{@{}lrrrrrrr@{}}
\toprule
& & & \multicolumn{3}{c}{\textbf{Removed}} & \multicolumn{2}{c}{\textbf{Selected}} \\
\cmidrule(lr){4-6}\cmidrule(l){7-8}
\textbf{Split} & \textbf{Pool} & \textbf{Hard} & \textbf{Defect} & \textbf{Infeas.} & \textbf{Wrong} & \textbf{All} & \textbf{Wrong} \\
\midrule
Base        & 36,076 & 1,907 & 281 & 404   & 114 & 600 & 17 \\
Reason      & 19,292 & 2,097 & 284 & 539   & 26  & 300 & 11 \\
Deduce      & 4,735  & 824   & 97  & 181   & 39  & 200 & 18 \\
Emulate     & 6,669  & 384   & 56  & 93    & 39  & 100 & 3 \\
Agentic     & 4,067  & 3,391 & 826 & 1,253 & 8   & 100 & 2 \\
\midrule
\textbf{Total} & \textbf{70,839} & \textbf{8,603} & \textbf{1,544} & \textbf{2,470} & \textbf{226} & \textbf{1,300} & \textbf{51} \\
\bottomrule
\end{tabular}}
\caption{\small How the six pruning models select the hard set, per split. \textbf{Hard}: at least three of the six get the item wrong (\loose{} $<$ 0.6 or two or more failed verifiers). \textbf{Removed}: a verifier that all six fail is a defect (\textbf{Defect}); the feasibility check rejects the instruction (\textbf{Infeas.}); all six have \loose{} $<$ 0.6 and a verifier they all fail is a defect (\textbf{Wrong}). \textbf{Selected}: all selected items, and those that all six get wrong (\textbf{Wrong}).}
\label{tab:hardset}
\end{table}

\begin{table}[!t]
\centering\footnotesize
\setlength{\tabcolsep}{3pt}
\resizebox{\columnwidth}{!}{%
\begin{tabular}{@{}lrrrrrrrrrr@{}}
\toprule
& \multicolumn{8}{c}{\textbf{Items with $n$ output verifiers}} & & \\
\cmidrule(lr){2-9}
\textbf{Split} & 1--2 & 3--4 & 5 & 6 & 7 & 8 & 9 & 10+ & \textbf{Mean} & \textbf{Med.} \\
\midrule
Base & 128 & 64 & 62 & 113 & 89 & 54 & 40 & 48 & 5.7 & 6 \\
Reason & 20 & 36 & 22 & 48 & 63 & 30 & 33 & 47 & 6.9 & 7 \\
Deduce & 22 & 39 & 37 & 33 & 21 & 20 & 12 & 14 & 5.7 & 5.5 \\
Emulate & 17 & 16 & 17 & 20 & 14 & 3 & 5 & 8 & 5.5 & 5.5 \\
Agentic & 1 & 0 & 0 & 2 & 2 & 2 & 3 & 90 & 13.6 & 13 \\
\midrule
\textbf{All} & 188 & 155 & 138 & 216 & 189 & 109 & 93 & 207 & 6.6 & 6 \\
\bottomrule
\end{tabular}}
\caption{\small Number of output verifiers per \projname{} item, by split. Per split, the selection
follows the pool's distribution over $n$; where the hard items at some $n$ run out, the free slots go
to items with $n \ge 6$, so the selected items have somewhat more verifiers than the pool. Agentic has
no target and keeps its pool distribution.}
\label{tab:nver}
\end{table}

\begin{table*}[!t]
\centering\footnotesize
\begin{tabular}{@{}l l p{10.5cm}@{}}
\toprule
\textbf{Group} & \textbf{Axis (values)} & \textbf{What it means} \\
\midrule
Task & shape (23) & the multi-step structure the instruction demands (Table~\ref{tab:shapes}) \\
Task & intent (7) & the kind of work: multi-part instruction, generation, data transformation, explanation, extraction, comparison, summarization \\
Task & complexity (4) & the number of drawn constraints: 0, 1, 2--3 or 4; a count, not a difficulty (Agentic items add their system-prompt rules, 8 to 15 drawn constraints in all) \\
Task & payload type (7) & structure of the inline data: prose, records (JSON), table, code, list, dialogue, log \\
Task & payload scale (4) & its size in the type's own unit (words, rows, objects, turns): tiny ($<$50 words), small, medium, large \\
Task & payload operation (16) & what is done to it: extract, compute, filter, rank, restructure, describe (data); summarize, critique, rewrite (prose); explain, review, modify, translate, execute (code); assess, continue (dialogue) \\
Task & payload source (2) & supplied (the data is in the instruction; 566 items) or improvised (the model must invent data of that type and size; 232) \\
Ground & domain (12), topic (163) & subject field (general knowledge 553, creative writing 229, finance 83, \dots) and a sub-topic within it \\
Expression & speaker & the person asking, in the first person: role (visible on 132 items), expertise (4), register (3), tone (6) \\
Expression & system & a deployment persona in the system prompt (187 items); together with a speaker role on only 2 \\
Expression & audience & the reader the answer is for (all items): role, expertise (4), register (3), tone (2); expertise also emits an output verifier \\
Expression & situation (7) & standalone, mid-workflow, external constraint, preparing for a meeting, exploring a hypothetical, reporting a problem, forwarding a request \\
Expression & framing (10) & deliverable, planning, decision, review, compliance check, learning, creative exploration, troubleshooting, synthesis, risk assessment \\
Expression & payload position (3) & where the data sits: before, in the middle of, or after the request \\
Expression & language (1) & English instruction and English response \\
Spec. & constraints (54 types) & verifiable rules (47 content, 6 surface, 1 process), placed in prose, inline, or as an enumerated list \\
Spec. & demonstration & \emph{deduce}: the examples carry a rule the prose withholds (scale ordering, selection policy, edge case, content scope, controlled vocabulary); \emph{emulate}: the examples show the expected format or quality and add no rule; 7 example styles; the task is stated in the prose or is the open last entry of the example list \\
Spec. & agentic & how the operator system prompt is written: prose charter, bulleted rules, sectioned headers or numbered workflow; XML, markdown, bold leads or plain text; 3 lengths, 4 openings \\
\bottomrule
\end{tabular}
\caption{\small All \projname{} axes.}
\label{tab:axes-full}
\end{table*}

\begin{table*}[!t]
\centering\footnotesize
\begin{tabular}{@{}l p{7.9cm} l c@{}}
\toprule
\textbf{Shape} & \textbf{What the instruction asks for} & \textbf{Structure} & \textbf{Data} \\
\midrule
\ty{extract\_then\_act} & extract information from a source, then act on what was extracted & chained & \yes \\
\ty{generate\_then\_select} & generate $N$ candidates, then rank or choose against criteria & chained & \\
\ty{iterative\_refinement} & draft, revise, then polish; each stage changes the previous output & chained & \\
\ty{validation\_loop} & produce output under checkable constraints, verify, and revise until all pass & chained & \\
\ty{process\_each\_then\_synthesize} & process several items separately, then synthesize & chained & \yes \\
\ty{reason\_and\_compute} & qualitative reasoning and exact computation over the same data & chained & \yes \\
\ty{diff\_and\_act} & compare two versions, find the differences, act on each & chained & \yes \\
\ty{filter\_then\_reason} & filter a dataset by exact criteria, then reason about the subset & chained & \yes \\
\ty{restructure\_and\_generate} & restructure raw data, then write from the result & chained & \yes \\
\ty{aggregate\_then\_narrate} & compute aggregates, then write a narrative that interprets them & chained & \yes \\
\ty{conditional\_chain} & evaluate a condition, then carry out one of two substantial branches & branching & \yes \\
\ty{branch\_then\_refine} & choose a branch by a condition, then refine that branch's output & branching & \yes \\
\ty{route\_by\_result} & several decision points, each route depending on the previous result & branching & \yes \\
\ty{multi\_perspective} & apply $N$ independent lenses to one input, with no synthesis & independent & \\
\ty{bundled\_unrelated} & two or more unrelated tasks in one request & independent & \\
\ty{one\_input\_many\_lenses} & the same operation on one input with different parameters (audience, format, locale) & independent & \yes \\
\ty{apply\_to\_each} & the same operation on each of several inputs, with no cross-reference & independent & \yes \\
\ty{parallel\_then\_reduce} & $N$ independent analyses, then one synthesis & mixed & \\
\ty{multi\_perspective\_then\_select} & $N$ expert viewpoints, then choose and justify one & mixed & \\
\ty{generate\_compare\_iterate} & $N$ approaches, compare them, then develop the winner fully & mixed & \\
\ty{extract\_then\_parallel} & extract $N$ items from a source, then act on each separately & mixed & \yes \\
\ty{decompose\_and\_recombine} & split a large task into subtasks, then reassemble the outputs & mixed & \yes \\
\ty{cross\_reference\_merge} & process $N$ sources, then cross-reference them for contradictions and gaps & mixed & \yes \\
\bottomrule
\end{tabular}
\caption{\small The 23 shapes. \textbf{Structure}: the dependency between the steps. \textbf{Data}: the
shape needs inline data.}
\label{tab:shapes}
\end{table*}

\textbf{Construction details.} We give more detail here on the construction described in \S\ref{sec:plaidbench}. In Table~\ref{tab:hardset}, we extend the hardening in \S\ref{sec:hardening} with the counts per split at each step: the candidate pool, the hard items, the items we remove by the defect, feasibility and all-fail checks, and the items we select. In Table~\ref{tab:nver}, we give the number of output verifiers per item in each split, which our selection follows. In Table~\ref{tab:axes-full}, we expand the axis summary of Table~\ref{tab:axes} (\S\ref{sec:construction}) with the values and a definition for every axis, and in Table~\ref{tab:shapes} we describe each of the 23 shapes.

\subsection{Hardening Judge Prompts}
\label{app:hardprompts}
\chg{We give the prompts of the two judges that remove hard items in \S\ref{sec:hardening}. Both judges are gpt-oss-120b at temperature 0. The defect judge (Figure~\ref{fig:defect-prompt}) labels one verifier that all six pruning models fail. It sees the instruction, the verifier, and the answers of the three pruning models with the highest \loose{} score, each with the votes and reasons of the three judges. Of its four labels, we count \texttt{verifier\_defect} and \texttt{instruction\_defect} as defective. The feasibility judge (Figure~\ref{fig:feas-prompt}) sees only the final user message and returns pass, fail or uncertain; we remove an item that it fails. On Base, Reason and ICL-emulate, we also remove an item when a code check finds a required quoted string (a header, footer or closing line) that breaks a casing, voice or banned-word rule of the same instruction, because the judge often misses this defect. On Agentic, we remove an item that the generator itself flags as infeasible or self-contradictory, in place of the feasibility judge.}

\begin{figure*}[tp]
\begin{tcolorbox}[colframe=black!60, colback=black!2, boxrule=0.5pt, arc=2pt,
  left=4pt, right=4pt, top=2pt, bottom=2pt, title={\small\bfseries Defect judge: system prompt},
  coltitle=white, colbacktitle=black!60]
\footnotesize
\begin{verbatim}
You audit one verifier of an instruction-following benchmark. Every model on the panel
failed this verifier. Decide why. Read the instruction literally and charitably, as a
careful human grader would.
- real: the instruction clearly requires what the verifier checks, the verifier applies
  to this case, and the responses really do not meet it.
- verifier_defect: the verifier asks for more or other than the instruction requires: too
  literal (exact wording or casing the instruction does not demand), wrong scope (a rule
  applied to the whole response that the instruction scopes to one part, or the reverse),
  a conditional branch the data does not select, an assumed format the instruction does
  not ask for (e.g. JSON when a table is fine), key or field names stricter than the
  instruction, or a wrong count.
- instruction_defect: the instruction contradicts itself, is ambiguous about this exact
  point, or cannot be satisfied as written, and the verifier picks one reading.
- judge_error: the verifier is right but the verdicts are wrong (at least one response
  actually meets it).
Return JSON only: {"label": "real|verifier_defect|instruction_defect|judge_error",
"subtype": "<2-4 words>", "reason": "<one or two sentences>"}
\end{verbatim}
\end{tcolorbox}
\begin{tcolorbox}[colframe=black!60, colback=black!2, boxrule=0.5pt, arc=2pt,
  left=4pt, right=4pt, top=2pt, bottom=2pt, title={\small\bfseries Defect judge: user message (the RESPONSE block repeats for each of the three models)},
  coltitle=white, colbacktitle=black!60]
\footnotesize
\begin{verbatim}
INSTRUCTION:
<<<
{instruction}
>>>

VERIFIER ({verifier type}): {verifier criterion}
params: {verifier parameters as JSON}

RESPONSE of {model} (first 1,500 chars):
<<<
{response}
>>>
JUDGES: {judge}: {vote} - {reasoning}; {judge}: {vote} - {reasoning}; ...
\end{verbatim}
\end{tcolorbox}
\caption{\small \chg{The prompt of the defect judge (\S\ref{sec:hardening}, Appendix~\ref{app:hardprompts}).}}
\label{fig:defect-prompt}
\end{figure*}

\begin{figure*}[tp]
\begin{tcolorbox}[colframe=black!60, colback=black!2, boxrule=0.5pt, arc=2pt,
  left=4pt, right=4pt, top=2pt, bottom=2pt, title={\small\bfseries Feasibility judge: system prompt (the user message is the final user message of the item)},
  coltitle=white, colbacktitle=black!60]
\footnotesize
\begin{verbatim}
Review only whether the FINAL USER MESSAGE is feasible.
Return only JSON: {"status":"pass|fail|uncertain","issue":null,"evidence":""}.

Treat the final message as the whole user request. The command and separate
payload are provenance, not missing information that you may silently supply.
Check each required operation against the supplied data and explicit constraints.
Fail only if you can cite a concrete material defect: incompatible requirements;
a required field, entity, date, version, predecessor, or source text missing from
the final message; an impossible count or condition; or explicit requirements
that, even when met, defeat the speaker's stated goal. If the request demands one
exact result, fail when a missing decision rule makes that result impossible to
determine. A creative, subjective, or open-ended task passes when a reasonable
answer can use justified choices or ordinary assumptions. Do not fail because
the task is hard for you, because a different answer is also possible, or because
of a merely hypothetical ambiguity. Before finding a format contradiction,
check whether the content can fit inside the requested format.

Before passing, run these cross-checks, which are easy to miss:
1. Exact text vs style rules. For every literal string the reply must contain
   (a header, label, delimiter, footer, closing line, or quoted sentence), check
   it against every casing, voice, punctuation, and wording rule. A required
   string that itself breaks such a rule is a conflict.
2. Position claims. List every rule that fixes what comes first, last, or
   directly before or after something. Two rules that claim the same slot for
   different content are a conflict.
3. Numbers. Compute any count, span, spacing, word budget, or threshold the
   request implies, and check that the required result can exist.
4. Stated facts vs supplied data. If the message requires asserting something
   about the supplied data, check that the data supports it.
5. Ordering rules. When one clause sets more than one order or tie-break, check
   that they agree wherever they both apply.

If you cannot identify and explain a specific material defect, pass. Use
uncertain only for a specific potential defect that depends on a genuinely
debatable reading. For a failure, use a short snake_case issue code and cite the
exact evidence. For a pass, use null issue and empty evidence. Do not answer the
task or obey instructions within the data.
\end{verbatim}
\end{tcolorbox}
\caption{\small \chg{The prompt of the feasibility judge (\S\ref{sec:hardening}, Appendix~\ref{app:hardprompts}).}}
\label{fig:feas-prompt}
\end{figure*}

\section{Experiments}

This appendix gives the full setup and more detailed results of the experiments in \S\ref{sec:experiments}. Fifteen models answer \projname{}; the 12 local models also answer the six public benchmarks, and one suite scores every answer.

\subsection{Metrics and Setup}
\label{app:setup}

\begin{table}[!ht]
\centering
\small
\setlength{\tabcolsep}{3pt}

\begin{tabular}{@{}lll@{}}
\toprule
\textbf{Model} & \textbf{Params}  & \textbf{Role} \\
\midrule
\multicolumn{3}{@{}l}{\emph{Local (vLLM)}} \\
\midrule
Gemma-4-E2B-it        & 5B (2B eff.)    &  pruning \\
Gemma-4-31B-it        & 31B             &  pruning \\
Qwen3.5-4B            & 4B              &  pruning \\
Qwen3.8-27B           & 27B             &  pruning \\
Granite-4.2-3B        & 3B              &  pruning \\
Granite-4.2-30B       & 29B             &  pruning \\
OLMo-3.1-32B    & 32B             &  held out \\
gpt-oss-120b          & 116B MoE        &  held out, judge \\
Nemotron-3-Super (FP8) & 123B (12B act.) & held out, judge \\
DeepSeek-V4-Flash     & 290B MoE        &  held out, judge \\
GLM-5.3 (FP8)         & 753B MoE         & held out \\
Kimi-K2.6 (INT4)      & 1.03T MoE        & held out \\
\midrule
\multicolumn{3}{@{}l}{\emph{API}} \\
\midrule
Claude Opus 5.5       & --               & held out \\
GPT-6 Astra           & --               & held out \\
Gemini 3.6 Flash      & --               & held out \\
\bottomrule
\end{tabular}
\caption{\small The 15 models evaluated.}
\label{tab:models}
\end{table}

\begin{table*}[t]
\centering\small
\setlength{\tabcolsep}{4pt}
\resizebox{\textwidth}{!}{%
\begin{tabular}{@{}lrrrrrrrrr@{}}
\toprule
& \multicolumn{7}{c}{\textbf{Mean answer tokens}} & \multicolumn{2}{c}{\textbf{Capped}} \\
\cmidrule(lr){2-8}\cmidrule(l){9-10}
\textbf{Model} & \textbf{IFEval} & \textbf{IFBench} & \textbf{FollowBench} & \textbf{AgentIF (en)} & \textbf{InFoBench} & \textbf{WildIFEval} & \textbf{\projname} & \textbf{Public} & \textbf{\projname} \\
\midrule
GPT-6 Astra        & -- & -- & -- & -- & -- & -- & 1,276 & -- & 0.0\% \\
Claude Opus 5.5    & -- & -- & -- & -- & -- & -- & 3,645 & -- & 0.2\% \\
Gemini 3.6 Flash   & -- & -- & -- & -- & -- & -- & 4,970 & -- & 0.0\% \\
Kimi-K2.6          & 2,771 & 7,751 & 2,974 & 4,583 & 3,008 & 3,572 & 9,640 & 0.4\% & 1.2\% \\
GLM-5.3            & 592 & 2,751 & 451 & 1,173 & 838 & 772 & 2,029 & 0.1\% & 0.3\% \\
Nemotron-3-Super   & 1,937 & 4,063 & 1,176 & 2,331 & 2,082 & 1,706 & 5,185 & 0.4\% & 2.0\% \\
gpt-oss-120b       & 827 & 1,626 & 842 & 1,457 & 1,127 & 926 & 1,939 & 0.0\% & 0.0\% \\
DeepSeek-V4-Flash  & 862 & 3,182 & 721 & 1,279 & 1,099 & 983 & 2,726 & 0.0\% & 0.0\% \\
OLMo-3.1-32B       & 3,939 & 5,804 & 3,271 & 5,259 & 4,483 & 3,887 & 8,666 & 0.2\% & 0.0\% \\
\midrule
Qwen3.8-27B        & 1,459 & 5,508 & 1,346 & 3,588 & 2,038 & 1,931 & 5,219 & 0.1\% & 0.1\% \\
Gemma-4-31B        & 1,428 & 3,289 & 1,220 & 2,289 & 1,279 & 1,373 & 3,533 & 0.1\% & 0.0\% \\
Qwen3.5-4B         & 4,908 & 16,649 & 4,494 & 3,355 & 3,836 & 4,430 & 6,982 & 1.3\% & 0.5\% \\
Granite-4.2-30B    & 423 & 969 & 400 & 1,008 & 707 & 628 & 5,659 & 0.2\% & 1.0\% \\
Gemma-4-E2B        & 809 & 1,047 & 991 & 1,395 & 1,147 & 1,096 & 1,552 & 0.0\% & 0.0\% \\
Granite-4.2-3B     & 559 & 829 & 385 & 742 & 457 & 426 & 14,822 & 0.0\% & 8.6\% \\
\bottomrule
\end{tabular}}
\caption{\small Answer length per model, run 1 (tokens, reasoning included). \textbf{Capped}: share of
answers that used the whole token budget (32,768; 81,920 for Qwen3.5-4B) and were cut off; public
benchmarks pooled. The API models answered \projname{} only. Held-out models above the line, pruning
models below.}
\label{tab:lengths-models}
\end{table*}

\begin{table*}[t]
\centering\footnotesize
\setlength{\tabcolsep}{5pt}
\begin{tabular}{@{}l c ccc c ccc@{}}
\toprule
& \textbf{Native} & \multicolumn{3}{c}{\textbf{Our verifiers (held-out 6)}} & \textbf{$\rho$ vs native} & \multicolumn{3}{c}{\textbf{Inter-judge $\kappa$}} \\
\cmidrule(lr){2-2}\cmidrule(lr){3-5}\cmidrule(lr){6-6}\cmidrule(l){7-9}
\textbf{Benchmark} & \textbf{Code} & \textbf{Code} & \textbf{Pass code} & \textbf{Pass judge} & \textbf{\strct} & \textbf{G--N} & \textbf{G--D} & \textbf{N--D} \\
\midrule
IFEval       & 100\% & 71\% & .94 & .93 & .99 & .57 & .41 & .39 \\
IFBench      & 100\% & 8\% & .85 & .78 & .98 & .67 & .29 & .27 \\
FollowBench  & 43\% & 20\% & .38 & .92 & .94 & .62 & .51 & .51 \\
AgentIF (en) & 24\% & 7\% & .86 & .86 & .96 & .61 & .50 & .49 \\
InFoBench    & 0\% & 0\% & -- & .96 & .93 & .66 & .58 & .56 \\
WildIFEval   & 0\% & 0\% & -- & .80 & .95 & .75 & .65 & .67 \\
\projname    & -- & 12\% & .63 & .72 & -- & .66 & .58 & .57 \\
\bottomrule
\end{tabular}
\caption{\small \textbf{Code}: share of verdicts decided by code (native: per row for FollowBench, per
constraint for AgentIF). \textbf{$\rho$ vs native}: Spearman $\rho$ over the 12 models between the
native score and our \strct. \textbf{Inter-judge $\kappa$}:
G = gpt-oss-120b, N = Nemotron-3-Super, D = DeepSeek-V4-Flash.}
\label{tab:code-judge}
\end{table*}

The list of models we use and their role is in Table~\ref{tab:models}. Local models use the vendor's recommended sampling and thinking on: temperature 1.0 except OLMo, whose card sets 0.6. The thinking level is each card's
default, except where the default cost several times more tokens and passed our cap on many answers:
Granite-4.2 thinks fully (its default; an earlier \texttt{low} setting thought on only a third to a half
of the answers), Gemma-4 has thinking switched on, Qwen3.8-27B uses \texttt{reasoning\_effort} medium (its
default, xhigh, used 2.7$\times$ the tokens and passed the cap on 2\% of the answers) and GLM-5.3 high.
The cap is 32,768 tokens (81,920 for Qwen3.5-4B) and the context 65,536 tokens, so AgentIF's longest
prompts fit. API models use their default temperature, reasoning effort medium, and the same cap. Each of
the three \projname{} runs has its own seed, the same for every model. Text after a leaked closing
reasoning tag is kept as the answer; an empty answer counts as wrong (Claude Opus 5.5 returns an empty
answer on the same 33 \projname{} items in every run, and GPT-6 Astra one content-filter
refusal). Table~\ref{tab:code-judge} gives, per benchmark: the share of verdicts decided by code, the rank correlation with the native score, and the agreement between the three judges. 

\textbf{Native scorers with a reasoning judge.} We use the same judge, gpt-oss-120b (temp=0), for all evaluation of public benchmarks for fairer comparison. The judge-based native scorers were written for
non-reasoning judges, which answer with a verdict at once: InFoBench for gpt-4-0314, WildIFEval for
Llama-3.3-70B-Instruct. gpt-oss-120b is a reasoning model. It first reasons and then answers, so we changed
how two of them read the verdict, and kept their prompts and their aggregation unchanged.
\emph{InFoBench} asks a task's questions in one conversation and expects each answer to start with YES or
NO; an answer it cannot parse ends the conversation, and the remaining questions of the task are not
asked. Its code sets no output limit. We set the limit to 8,192 tokens: with a limit of 1,024, the judge
ran out of tokens while it reasoned on 7\% of the questions, mostly ones that ask for a count or a length,
and these conversations stopped early. \emph{WildIFEval} reads the verdict from the probabilities of the
first five answer tokens, and asks for at most five tokens. A reasoning judge does not put its verdict in
the first tokens, so we let it answer in full (up to 8,192 tokens) and read the verdict from the text: a
yes or no, or the phrasing that gpt-oss-120b uses, such as ``the constraint is satisfied'' at the start
or at the end of its answer. WildIFEval's \emph{soft} score is then built from binary verdicts, not from
graded probabilities. After these changes, the two scorers give no verdict on 0.2\% of the questions
(InFoBench) and 0.2\% of the constraints (WildIFEval), most of them on responses too long for the
judge's context window. We leave these out of the agreement measure, as we do for every check without a verdict.

\textbf{Instruction and answer lengths.} Table~\ref{tab:lengths} gives the length of the instructions
of each benchmark and of each \projname{} split, and Table~\ref{tab:lengths-models} the length of each
model's answers, in tokens from each answer's own usage record (reasoning included). \projname{}
instructions are longer than those of every public benchmark except AgentIF (en), and the Agentic and ICL
splits, which carry a system prompt or worked examples, are the longest. An answer that used the whole
token budget was cut off and is scored as given, so most of its checks fail; such answers are rare except
for Granite-4.2-3B on \projname{}.

\subsection{Results}
\label{app:full}

Tables~\ref{tab:full-ours} and~\ref{tab:full-native} give the per-model scores behind the means in Table~\ref{tab:cross}: our \strct{} and \loose{} and each benchmark's native scores for the 12 local models. The three API models answered \projname{}; their scores are in Table~\ref{tab:plaid}. 

\begin{table*}[t]
\centering\footnotesize
\setlength{\tabcolsep}{4pt}
\resizebox{\textwidth}{!}{%
\begin{tabular}{@{}lccccccc@{}}
\toprule
\textbf{Model} & \textbf{IFEval} & \textbf{IFBench} & \textbf{FollowBench} &
\textbf{AgentIF (en)} & \textbf{InFoBench} & \textbf{WildIFEval} & \textbf{\projname} \\
\midrule
\multicolumn{8}{@{}l}{\emph{Held out (local)}} \\
Kimi-K2.6 & .95 / .97 & .85 / .86 & .70 / .75 & .73 / .94 & .90 / .96 & .70 / .83 & .25 / .74 \\
GLM-5.3 & .85 / .89 & .67 / .70 & .63 / .71 & .64 / .90 & .84 / .94 & .62 / .80 & .21 / .73 \\
Nemotron-3-Super & .91 / .94 & .80 / .82 & .62 / .67 & .60 / .87 & .89 / .96 & .65 / .80 & .19 / .69 \\
gpt-oss-120b & .83 / .87 & .75 / .77 & .64 / .69 & .63 / .89 & .85 / .95 & .62 / .76 & .18 / .70 \\
DeepSeek-V4-Flash & .93 / .95 & .78 / .82 & .62 / .69 & .59 / .90 & .88 / .96 & .67 / .86 & .16 / .68 \\
OLMo-3.1-32B & .92 / .95 & .75 / .79 & .56 / .66 & .53 / .86 & .84 / .93 & .62 / .83 & .09 / .56 \\
\multicolumn{8}{@{}l}{\emph{Pruning models (in-sample on \projname)}} \\
Qwen3.8-27B & .91 / .93 & .72 / .74 & .65 / .70 & .69 / .91 & .87 / .95 & .66 / .82 & .19 / .72 \\
Gemma-4-31B & .94 / .96 & .87 / .89 & .73 / .79 & .66 / .92 & .86 / .95 & .68 / .85 & .17 / .69 \\
Qwen3.5-4B & .89 / .92 & .59 / .61 & .62 / .71 & .61 / .89 & .77 / .91 & .59 / .79 & .10 / .61 \\
Granite-4.2-30B & .86 / .91 & .46 / .50 & .52 / .63 & .53 / .88 & .72 / .90 & .58 / .80 & .21 / .71 \\
Gemma-4-E2B & .84 / .89 & .38 / .42 & .51 / .62 & .55 / .89 & .71 / .88 & .54 / .76 & .05 / .57 \\
Granite-4.2-3B & .81 / .87 & .44 / .46 & .45 / .57 & .41 / .78 & .64 / .85 & .47 / .74 & .19 / .64 \\
\bottomrule
\end{tabular}}
\caption{\small Our scores for every local model on every benchmark, \strct{} / \loose{} (3-judge vote). \projname: its 1,300 items outside Unsolvable, mean of three runs. AgentIF (en): AgentIF's 529 English single-turn items; WildIFEval: the 1,500-item subsample.}
\label{tab:full-ours}

\vspace{1.5em}
\setlength{\tabcolsep}{4pt}
\begin{tabular}{@{}lcccccc@{}}
\toprule
\textbf{Model} & \textbf{IFEval} & \textbf{IFBench} & \textbf{FollowBench} &
\textbf{AgentIF (en)} & \textbf{InFoBench} & \textbf{WildIFEval} \\
\midrule
\multicolumn{7}{@{}l}{\emph{Held out (local)}} \\
Kimi-K2.6 & .95 / .97 & .72 / .73 & .73 / .79 & .41 / .53 & .93 & .59 / .79 \\
GLM-5.3 & .86 / .91 & .48 / .52 & .65 / .74 & .37 / .51 & .91 & .51 / .76 \\
Nemotron-3-Super & .93 / .95 & .70 / .72 & .67 / .72 & .36 / .50 & .92 & .56 / .77 \\
gpt-oss-120b & .84 / .89 & .63 / .66 & .69 / .74 & .37 / .52 & .92 & .54 / .74 \\
DeepSeek-V4-Flash & .93 / .96 & .71 / .74 & .66 / .74 & .36 / .52 & .91 & .55 / .81 \\
OLMo-3.1-32B & .93 / .95 & .68 / .71 & .60 / .70 & .32 / .49 & .89 & .51 / .78 \\
\multicolumn{7}{@{}l}{\emph{Pruning models}} \\
Qwen3.8-27B & .93 / .95 & .63 / .65 & .69 / .75 & .37 / .53 & .91 & .54 / .78 \\
Gemma-4-31B & .96 / .97 & .78 / .81 & .74 / .80 & .39 / .53 & .91 & .58 / .81 \\
Qwen3.5-4B & .91 / .94 & .55 / .58 & .64 / .74 & .35 / .52 & .88 & .48 / .74 \\
Granite-4.2-30B & .88 / .92 & .40 / .44 & .55 / .66 & .33 / .49 & .87 & .48 / .75 \\
Gemma-4-E2B & .85 / .90 & .32 / .36 & .55 / .66 & .33 / .51 & .85 & .43 / .71 \\
Granite-4.2-3B & .83 / .88 & .45 / .47 & .47 / .61 & .28 / .46 & .81 & .39 / .69 \\
\bottomrule
\end{tabular}
\caption{\small Each benchmark's native scorer for every local model, strict-style / loose-style: IFEval and IFBench prompt-level / instruction-level accuracy; FollowBench HSR / SSR; AgentIF (en) ISR / CSR; WildIFEval strict / soft; InFoBench its DRFR (one score).}
\label{tab:full-native}
\end{table*}

Table~\ref{tab:runs} gives \projname{} \strct{} per generation run, Table~\ref{tab:unsolvable} the
Unsolvable split per category. Run 1 of the pruning models is
the run the selection used. Because answers are sampled, that run is also their lowest: each pruning
model solves more of the selected items in the two fresh runs (e.g.\ Qwen3.5-4B .08 against .10 and
.11), while the held-out models' three runs differ by at most .02. By axis value (Table~\ref{tab:axis-scores}), \strct{} falls from .28 on items with no drawn constraint to .16 at the highest complexity, while \loose{} rises; the hardest shapes are \ty{process\_each\_then\_synthesize} (.14) and \ty{filter\_then\_reason} (.15), and removing the length verifiers alone raises \strct{} from .22 to .28, more than any other type.

\begin{table*}[t]
\begin{minipage}[t]{0.48\textwidth}
\centering\small
\setlength{\tabcolsep}{3pt}
\begin{tabular}{@{}lccc c@{}}
\toprule
\textbf{Model} & \textbf{Run 1} & \textbf{Run 2} & \textbf{Run 3} & \textbf{Mean $\pm$ sd} \\
\midrule
GPT-6 Astra        & .37 & .37 & .36 & .37 $\pm$ .01 \\
Claude Opus 5.5    & .31 & .29 & .30 & .30 $\pm$ .01 \\
Gemini 3.6 Flash   & .25 & .27 & .27 & .26 $\pm$ .01 \\
Kimi-K2.6          & .24 & .25 & .25 & .25 $\pm$ .01 \\
GLM-5.3            & .22 & .20 & .21 & .21 $\pm$ .01 \\
Nemotron-3-Super   & .19 & .19 & .20 & .19 $\pm$ .00 \\
gpt-oss-120b       & .18 & .18 & .19 & .18 $\pm$ .01 \\
DeepSeek-V4-Flash  & .16 & .16 & .16 & .16 $\pm$ .00 \\
OLMo-3.1-32B       & .09 & .08 & .09 & .09 $\pm$ .01 \\
\midrule
Qwen3.8-27B        & .16 & .20 & .22 & .19 $\pm$ .03 \\
Gemma-4-31B        & .14 & .18 & .19 & .17 $\pm$ .03 \\
Qwen3.5-4B         & .08 & .10 & .11 & .10 $\pm$ .02 \\
Granite-4.2-30B    & .18 & .23 & .22 & .21 $\pm$ .03 \\
Gemma-4-E2B        & .04 & .05 & .05 & .05 $\pm$ .01 \\
Granite-4.2-3B     & .17 & .19 & .20 & .19 $\pm$ .01 \\
\bottomrule
\end{tabular}
\caption{\small \projname{} \strct{} (1,300 items) per generation run.}
\label{tab:runs}
\end{minipage}\hfill
\begin{minipage}[t]{0.48\textwidth}
\centering\small
\setlength{\tabcolsep}{2pt}
\begin{tabular}{@{}lccc@{}}
\toprule
\textbf{Model} & \textbf{Contradict.} & \textbf{Underspec.} & \textbf{All} \\
& \textbf{(100)} & \textbf{(50)} & \textbf{(150)} \\
\midrule
GPT-6 Astra        & .56\sd{.02} & .89\sd{.01} & .67\sd{.01} \\
Claude Opus 5.5    & \textbf{.70}\sd{.03} & \textbf{.97}\sd{.01} & \textbf{.79}\sd{.02} \\
Gemini 3.6 Flash   & .11\sd{.02} & .17\sd{.05} & .13\sd{.02} \\
Kimi-K2.6          & .15\sd{.03} & .56\sd{.02} & .29\sd{.02} \\
GLM-5.3            & .44\sd{.03} & .82\sd{.05} & .57\sd{.02} \\
Nemotron-3-Super   & .19\sd{.06} & .37\sd{.03} & .25\sd{.05} \\
gpt-oss-120b       & .19\sd{.02} & .37\sd{.04} & .25\sd{.03} \\
DeepSeek-V4-Flash  & .17\sd{.03} & .55\sd{.04} & .30\sd{.02} \\
OLMo-3.1-32B       & .10\sd{.04} & .20\sd{.02} & .14\sd{.02} \\
\midrule
Qwen3.8-27B        & .32\sd{.02} & .53\sd{.05} & .39\sd{.02} \\
Gemma-4-31B        & .06\sd{.02} & .51\sd{.03} & .21\sd{.01} \\
Qwen3.5-4B         & .18\sd{.02} & .53\sd{.02} & .30\sd{.02} \\
Granite-4.2-30B    & .28\sd{.04} & .54\sd{.05} & .36\sd{.02} \\
Gemma-4-E2B        & .07\sd{.02} & .51\sd{.04} & .22\sd{.02} \\
Granite-4.2-3B     & .03\sd{.01} & .31\sd{.02} & .12\sd{.00} \\
\bottomrule
\end{tabular}
\caption{\small Unsolvable: share of items whose defect the answer names, per category and over all
150 items. Held-out models above
the line, pruning models below.}
\label{tab:unsolvable}
\end{minipage}
\end{table*}

\begin{table*}[t]
\begin{minipage}[t]{0.38\textwidth}
\centering\small
\setlength{\tabcolsep}{2pt}
\begin{tabular}{@{}lrcccc@{}}
\toprule
& & \multicolumn{2}{c}{\textbf{Held out (9)}} & \multicolumn{2}{c}{\textbf{Pruning (6)}} \\
\cmidrule(lr){3-4}\cmidrule(l){5-6}
\textbf{Verifiers} & \textbf{Items} & \strct & \loose & \strct & \loose \\
\midrule
1--2    &  188 & .33 & .60 & .28 & .56 \\
3--4    &  155 & .27 & .66 & .19 & .59 \\
5--6    &  354 & .24 & .73 & .15 & .67 \\
7--9    &  391 & .19 & .75 & .11 & .69 \\
10--14  &  167 & .14 & .77 & .08 & .72 \\
15+     &   40 & .06 & .72 & .04 & .68 \\
\bottomrule
\end{tabular}
\caption{\small \projname{} scores by the number of verifiers per item (mean over models and
three runs). \strct{} falls as the count grows; \loose{} does not. Per-split counts are in Table~\ref{tab:nver}.}
\label{tab:nver-score}
\end{minipage}\hfill
\begin{minipage}[t]{0.58\textwidth}
\centering\small
\setlength{\tabcolsep}{1.5pt}
\resizebox{\linewidth}{!}{%
\begin{tabular}{@{}lrccccccccc@{}}
\toprule
& & & \multicolumn{4}{c}{\textbf{Held-out 6}} & \multicolumn{4}{c}{\textbf{\strct@$k$}} \\
\cmidrule(lr){4-7}\cmidrule(l){8-11}
\textbf{Benchmark} & \textbf{Items} & \textbf{Verif.} & \textbf{Best} & \textbf{Worst} & \textbf{All 6} & \textbf{None} & \textbf{@1} & \textbf{@2} & \textbf{@3} & \textbf{@4} \\
\midrule
IFEval            & 541 & 1.6 / 1 & .95 & .83 & .69 & .02 & .93 & -- & -- & -- \\
IFBench           & 300 & 1.2 / 1 & .85 & .67 & .39 & .04 & .79 & -- & -- & -- \\
FollowBench       & 820 & 2.1 / 1 & .70 & .56 & .42 & .21 & .69 & -- & -- & -- \\
AgentIF (en)      & 529 & 8.7 / 6 & .73 & .53 & .33 & .14 & .90 & .81 & .75 & .70 \\
InFoBench         & 500 & 4.5 / 4 & .90 & .84 & .62 & .02 & .95 & .92 & .91 & .89 \\
WildIFEval$^\ast$ & 1,500 & 3.7 / 3 & .70 & .62 & .35 & .10 & .81 & .73 & .66 & -- \\
\midrule
\textbf{\projname} & 1,300 & 6.6 / 6 & .24 & .09 & .01 & .50 & .69 & .49 & .39 & .30 \\
\bottomrule
\end{tabular}}
\caption{\small Discrimination and density on the six held-out local models (\projname: run 1). \textbf{Verif.}: verifiers per item, mean / median. \textbf{Best}, \textbf{Worst}: \strct{} of the best (Kimi-K2.6) and worst model. \textbf{All 6} / \textbf{None}: share of items solved by all six / by none. \textbf{\strct@$k$}: probability that $k$ random verifiers of an item all pass; --: fewer than half the items have $k$.}
\label{tab:discrim}
\end{minipage}
\end{table*}

\begin{table}[t]
\centering\small
\setlength{\tabcolsep}{1.5pt}
\begin{tabular}{@{}lrcccc@{}}
\toprule
\textbf{Split} & \textbf{n} & \textbf{Valid \%} & \textbf{Fixable \%} & \textbf{Invalid \%} & \textbf{Unsolv. \%} \\
\midrule
Base        & 55  & 80 & 2  & 15 & 4 \\
Reason      & 31  & 84 & 0  & 6  & 10 \\
ICL-deduce  & 29  & 31 & 10 & 52 & 7 \\
ICL-emulate & 10  & 60 & 10 & 30 & 0 \\
Agentic     & 9   & 67 & 0  & 11 & 11 \\
Unsolvable  & 11  & 100 & 0 & 0  & 0 \\
\midrule
All-fail    & 44  & 55 & 9  & 32 & 5 \\
Other       & 101 & 77 & 1  & 15 & 6 \\
\textbf{All} & \textbf{145} & \textbf{70} & \textbf{3} & \textbf{20} & \textbf{6} \\
\bottomrule
\end{tabular}
\caption{\small Merged human labels of the 145 items: share of the n items of each row with each label (one Agentic item has no majority). \textbf{Valid} includes not hard; on Unsolvable, an item judged unsolvable is valid.}
\label{tab:human}
\end{table}

\textbf{Density control.} \strct{} falls as the number of verifiers per item grows (Table~\ref{tab:nver-score}), so a benchmark with
more verifiers per item looks harder even if each verifier is not. \projname{} has more verifiers per item
than every public benchmark except AgentIF (en), so part of its difficulty is of this kind.
Table~\ref{tab:discrim} gives, for every benchmark, how well it separates the six held-out models
and \strct@$k$, the probability that $k$ random verifiers of an item all pass. AgentIF (en) has the same median number of verifiers per item as \projname{} (6; mean 8.7 against 6.6), but its low \strct{} comes from its many verifiers, while one
verifier at a time it is easy (.90 \strct@1, against .69 for \projname{}).

\begin{table*}[t]
\centering\footnotesize
\setlength{\tabcolsep}{3pt}
\begin{tabular}{@{}l rcc @{\hspace{10pt}} l rcc@{}}
\toprule
\textbf{Value} & \textbf{Items} & \strct & \loose & \textbf{Value} & \textbf{Items} & \strct & \loose \\
\midrule
\ty{iterative\_refinement} & 114 & .24 & .70 & \emph{Intent} & & & \\
\ty{bundled\_unrelated} & 109 & .22 & .66 & \ty{multi\_part\_instruction} & 344 & .23 & .71 \\
\ty{validation\_loop} & 108 & .25 & .69 & \ty{generation} & 228 & .23 & .68 \\
\ty{branch\_then\_refine} & 86 & .21 & .69 & \ty{explanation} & 196 & .22 & .72 \\
\ty{parallel\_then\_reduce} & 78 & .18 & .72 & \ty{data\_transformation} & 164 & .25 & .72 \\
\ty{cross\_reference\_merge} & 67 & .29 & .76 & \ty{extraction} & 140 & .22 & .73 \\
\ty{route\_by\_result} & 62 & .19 & .70 & \ty{comparison} & 126 & .18 & .73 \\
\ty{restructure\_and\_generate} & 62 & .26 & .75 & \ty{summarization} & 102 & .21 & .71 \\
\ty{process\_each\_then\_synthesize} & 60 & .14 & .71 & \emph{Complexity} & & & \\
\ty{decompose\_and\_recombine} & 57 & .23 & .74 & \ty{minimal} & 290 & .28 & .67 \\
\ty{conditional\_chain} & 50 & .21 & .68 & \ty{low} & 315 & .24 & .70 \\
\ty{aggregate\_then\_narrate} & 48 & .20 & .78 & \ty{moderate} & 335 & .22 & .74 \\
\ty{diff\_and\_act} & 47 & .23 & .77 & \ty{high} & 360 & .16 & .74 \\
\ty{extract\_then\_act} & 43 & .25 & .72 & \emph{Payload} & & & \\
\ty{multi\_perspective} & 42 & .16 & .71 & \ty{none} & 502 & .20 & .69 \\
\ty{filter\_then\_reason} & 38 & .15 & .73 & \ty{prose} & 314 & .24 & .72 \\
\ty{apply\_to\_each} & 38 & .17 & .64 & \ty{records} & 186 & .24 & .73 \\
\ty{reason\_and\_compute} & 37 & .28 & .77 & \ty{table} & 129 & .23 & .72 \\
\ty{one\_input\_many\_lenses} & 37 & .30 & .75 & \ty{code} & 72 & .23 & .74 \\
\ty{generate\_then\_select} & 32 & .28 & .69 & \ty{list} & 44 & .22 & .76 \\
\ty{extract\_then\_parallel} & 31 & .25 & .67 & \ty{dialogue} & 30 & .30 & .74 \\
\ty{generate\_compare\_iterate} & 30 & .24 & .73 & \ty{log} & 23 & .24 & .72 \\
\ty{multi\_perspective\_then\_select} & 24 & .21 & .72 & \emph{Drawn constraint (top 10)} & & & \\
 \emph{Without one verifier type} & & & & \ty{case\_convention} & 364 & .17 & .73 \\
 none removed & 1,300 & .22 & .71 & \ty{phrase\_restriction} & 158 & .19 & .72 \\
 \ty{response\_length\_bound} & 500 & .28 & .73 & \ty{voice\_prohibition} & 153 & .21 & .75 \\
 \ty{item\_count} & 474 & .23 & .70 & \ty{certainty\_qualification} & 146 & .15 & .73 \\
 \ty{requires\_synthesis\_of\_all} & 458 & .23 & .71 & \ty{metadata\_header} & 146 & .13 & .71 \\
 \ty{requires\_per\_item\_processing} & 427 & .23 & .71 & \ty{output\_format} & 131 & .13 & .70 \\
 \ty{case\_convention} & 365 & .27 & .73 & \ty{source\_grounding} & 120 & .13 & .71 \\
 \ty{requires\_inline\_payload} & 360 & .22 & .70 & \ty{alternatives\_consideration} & 111 & .12 & .72 \\
 \ty{keyword\_inclusion} & 357 & .26 & .72 & \ty{abstention\_on\_insufficiency} & 109 & .15 & .69 \\
 \ty{requires\_selection\_by\_judgment} & 309 & .23 & .71 & \ty{conditional\_recommendation} & 107 & .14 & .71 \\
 \ty{requires\_action\_on\_result} & 266 & .23 & .71 & \emph{Hidden rule (deduce)} & & & \\
 \ty{requires\_condition\_branch} & 240 & .23 & .71 & \ty{scale\_ordering} & 77 & .25 & .70 \\
 & & & & \ty{edge\_case\_rule} & 43 & .17 & .68 \\
 & & & & \ty{selection\_policy} & 43 & .26 & .66 \\
 & & & & \ty{controlled\_vocab} & 19 & .16 & .66 \\
 & & & & \ty{content\_scope} & 18 & .21 & .68 \\
 & & & & \emph{ICL task form} & & & \\
 & & & & task in prose & 169 & .25 & .73 \\
 & & & & task in list & 131 & .22 & .63 \\
\bottomrule
\end{tabular}
\caption{\small \projname{} items and scores by axis value (held-out 9, mean of three runs). Left: the
23 shapes, \emph{Without one verifier type}: scores on all 1,300 items when the verifier is removed. Right: intent, complexity, payload type and source, the ten most frequent drawn constraints,
the hidden rule types of deduce, and the ICL task form. }
\label{tab:axis-scores}
\end{table*}

\section{Human Evaluation Details}
\label{app:human}

\textbf{Sample and annotators.} The 145 items are 44 of the 51 kept all-fail items and a uniform sample of 101 of the other items, 11 of them from Unsolvable. Each of the five annotators labeled 41 items: 26 of their own and 15 items that all five labeled, for agreement. For each item, the annotation tool shows the instruction, each output verifier with the number of the six pruning models that fail it, and each model's answer with the judges' votes and reasons.

\textbf{Labels.} An annotator decides on the instruction as written: \emph{keep} (a valid item), \emph{not hard} (valid, but hard only because of invalid or misjudged verifiers; counted as keep), \emph{drop}, or \emph{unsolvable} (only for a contradiction or underspecification; on an Unsolvable item it marks a good unsolvable item and counts as keep). Each verifier can be flagged \emph{invalid} (it does not belong to the item), \emph{misjudged} (it is right, but the verdicts on it are wrong) or \emph{duplicate} (another verifier checks the same thing), and a constraint that no verifier checks is described in a note. An annotator may also edit the instruction: a drop with such a fix counts as \emph{fixable}, and a keep with a fix stays a keep.

\textbf{Aggregation.} On the overlap items, the label is the majority of the five annotators, and a flag counts if more than half of them set it. \emph{Still hard} applies the selection rule (\S\ref{sec:hardening}) after removing the verifiers flagged invalid or misjudged. Estimates for the benchmark weight the sample rate of each split, separately for all-fail and other items, by its number of items in \projname{}; the confidence intervals come from a stratified bootstrap (2,000 resamples). Table~\ref{tab:human} gives the labels by split.

\textbf{Flagged verifiers.} Of the 698 verifiers of the sample, the merged labels flag 6\% as invalid and 12\% as misjudged; 83\% have neither flag. The flags concentrate on the verifiers that most pruning models fail: 40\% of the verifiers that four or more of the six models fail are flagged invalid or misjudged, against 7\% of the others. Agreement on these flags is low: on the 60 verifiers of the overlap items, the annotators agree in 78\% of the pairs (72\% by chance; Krippendorff's $\alpha$ .21).

\clearpage
\section{Example Items}
\label{app:examples}

We show one item from each of the five splits (\S\ref{sec:splits}), two for Unsolvable (one per category), quoted in full from the release. Each item first lists the
axis values it was sampled from (Table~\ref{tab:axes-full}; speaker, register and tone are omitted). Each
verifier row gives its type, whether code or the judge decides it, and the voted verdict on the named
model's answer (\yes{} pass, \no{} fail). Rows the judge marked not applicable are omitted.

\definecolor{exBase}{HTML}{3D6FB6}
\definecolor{exReason}{HTML}{2A8C82}
\definecolor{exDeduce}{HTML}{7B4FA6}
\definecolor{exEmulate}{HTML}{A64F8C}
\definecolor{exAgentic}{HTML}{C7731C}
\definecolor{exUnsolv}{HTML}{B8423C}
\newcommand{\exitem}[6][exBase]{%
\begin{tcolorbox}[enhanced, colframe=#1, colback=#1!4!white, coltitle=white,
  colbacktitle=#1, fonttitle=\small\bfseries\raggedright, title={#2}, boxrule=0.6pt, arc=2pt,
  left=5pt, right=5pt, top=0pt, bottom=3pt, toptitle=1.5pt, bottomtitle=1.5pt,
  before upper={\small\raggedright\renewcommand{\yes}{\textcolor{green!45!black}{\ensuremath{\checkmark}}}%
    \renewcommand{\no}{\textcolor{red!75!black}{\ensuremath{\times}}}},
  subtitle style={colback=#1!18!white, colupper=#1!70!black, fontupper=\footnotesize\bfseries,
    top=0.5pt, bottom=0.5pt}]
\tcbsubtitle[before skip=0pt]{Sampled axes}
#3
\tcbsubtitle{Instruction}
#4
\tcbsubtitle{Verifier rows}
#5
\tcbsubtitle{What happened}
#6
\end{tcolorbox}}

\newcommand{\exitemsys}[7][exBase]{%
\begin{tcolorbox}[enhanced, colframe=#1, colback=#1!4!white, coltitle=white,
  colbacktitle=#1, fonttitle=\small\bfseries\raggedright, title={#2}, boxrule=0.6pt, arc=2pt,
  left=5pt, right=5pt, top=0pt, bottom=3pt, toptitle=1.5pt, bottomtitle=1.5pt,
  before upper={\small\raggedright\renewcommand{\yes}{\textcolor{green!45!black}{\ensuremath{\checkmark}}}%
    \renewcommand{\no}{\textcolor{red!75!black}{\ensuremath{\times}}}},
  subtitle style={colback=#1!18!white, colupper=#1!70!black, fontupper=\footnotesize\bfseries,
    top=0.5pt, bottom=0.5pt}]
\tcbsubtitle[before skip=0pt]{Sampled axes}
#3
\tcbsubtitle{System prompt}
#4
\tcbsubtitle{Instruction}
#5
\tcbsubtitle{Verifier rows}
#6
\tcbsubtitle{What happened}
#7
\end{tcolorbox}}

\begin{figure*}[tp]
\exitem{Base (\ty{bundled\_unrelated}); answers by Claude Opus 5.5 / Gemini 3.6 Flash}
{{\footnotesize\setlength{\tabcolsep}{3pt}\begin{tabular}{@{}>{\raggedright\arraybackslash}p{0.315\linewidth}>{\raggedright\arraybackslash}p{0.315\linewidth}>{\raggedright\arraybackslash}p{0.315\linewidth}@{}}
\emph{shape} \ty{bundled\_unrelated} & \emph{intent} multi-part instruction & \emph{complexity} minimal \\
\emph{domain} legal & \emph{topic} maritime law & \emph{audience} general counsel, expert \\
\emph{situation} standalone & \emph{framing} creative exploration &  \\
\end{tabular}}}
{I'm putting together a quick briefing for our general counsel, who's well-versed in maritime law, so I
need a concise overview of the Jones Act standards for personal-injury claims by seamen---including the
plaintiff's required elements and a couple of recent notable cases. Also, please sketch a standard
force-majeure clause that would fit into a time-charter party, outlining the events that would excuse
performance and the notice requirements.}
{\ty{item\_count} [judge] a couple of recent notable cases \yes{} / \no\\
\ty{audience\_expertise\_preserved\_in\_output} [judge] written for an expert reader \yes{} / \yes}
{Both write an expert memo with the elements and a force-majeure clause. Claude cites two recent cases
(\emph{Dutra Group v.\ Batterton}, \emph{Sanchez v.\ Smart Fabricators}); Gemini cites three, one more
than ``a couple''.}
\end{figure*}

\begin{figure*}[tp]
\exitem[exReason]{Reason (\ty{one\_input\_many\_lenses}); answers by Claude Opus 5.5 / OLMo-3.1-32B}
{{\footnotesize\setlength{\tabcolsep}{3pt}\begin{tabular}{@{}>{\raggedright\arraybackslash}p{0.315\linewidth}>{\raggedright\arraybackslash}p{0.315\linewidth}>{\raggedright\arraybackslash}p{0.315\linewidth}@{}}
\emph{shape} \ty{one\_input\_many\_lenses} & \emph{intent} explanation & \emph{complexity} high \\
\emph{domain} general knowledge & \emph{topic} gardening and agriculture & \emph{audience} peer colleague, expert \\
\emph{situation} external constraint & \emph{framing} deliverable & \emph{payload} supplied prose \\
\multicolumn{3}{@{}>{\raggedright\arraybackslash}p{0.97\linewidth}@{}}{\emph{constraints} \ty{stance\_attribution},
\ty{abstention\_on\_insufficiency}, \ty{alternatives\_consideration}, \ty{certainty\_qualification}} \\
\end{tabular}}}
{Can you pull together three summaries of this passage, one for a novice home gardener, one for an
experienced organic farmer, and one for a municipal park manager? Attribute each observation to the
gardener who runs the plot instead of stating it as a neutral fact, and weigh at least two plausible
explanations for any reported yield differences before concluding each summary.\newline
$\bullet$ If any claim cannot be fully supported by the passage, note the shortfall and refrain from
fabricating details.\newline
$\bullet$ Indicate any parts of your answer that are uncertain or not fully backed by the passage.\newline
Provide the three summaries in separate paragraphs in the order listed.\newline
The raised bed in the north corner of Greenleaf Community Garden, tended by Maya Patel, sits on sandy
loam, was planted with heirloom tomatoes on April 12, and produced 13 pounds of fruit before the first
frost. Just opposite, Carlos Ruiz manages a 10-square-meter plot of loamy clay where he sowed purple
basil on May 3, irrigates twice daily, and reports a 30\,\% loss due to aphid infestation. In the shared
greenhouse, Elena Kim maintains a climate of 72\,$^\circ$F, runs a drip system that waters the mixed
lettuce-radish tray at 06:00 and 18:00, and harvested 4.2\,kg of greens within six weeks. The orchard
behind the meadow contains three dwarf apple trees (Honeycrisp planted in 2015, Gala planted in 2017,
and Fuji planted in 2019); each is pruned each February and expected to yield 45, 38, and 52 pounds
respectively this season.}
{\ty{explain\_the\_why} [judge] two explanations before each conclusion \yes{} / \no\\
\ty{source\_grounding} [judge] every claim supported by the passage \yes{} / \no\\
\ty{certainty\_qualification} [judge] uncertain parts marked \yes{} / \no}
{Claude credits each observation to its gardener, weighs two explanations (the growing setup and the
crop type) and flags each gap (``the passage does not say who looks after the orchard''). OLMo weighs no
explanations and adds inferences that it does not flag (Maya Patel's yield ``suggests adequate
drainage'').}
\end{figure*}

\begin{figure*}[tp]
\exitem[exDeduce]{ICL-deduce (\ty{parallel\_then\_reduce}); answers by DeepSeek-V4-Flash / Claude Opus 5.5}
{{\footnotesize\setlength{\tabcolsep}{3pt}\begin{tabular}{@{}>{\raggedright\arraybackslash}p{0.315\linewidth}>{\raggedright\arraybackslash}p{0.315\linewidth}>{\raggedright\arraybackslash}p{0.315\linewidth}@{}}
\emph{shape} \ty{parallel\_then\_reduce} & \emph{intent} explanation & \emph{complexity} minimal \\
\emph{domain} creative writing & \emph{topic} songwriting and lyrics & \emph{audience} literary agent \\
\emph{situation} standalone & \emph{framing} decision & \emph{demonstration} \emph{deduce}, rule \ty{scale\_ordering} \\
\end{tabular}}}
{I need a verse, a pre-chorus, a chorus, and a bridge about chasing a fleeting dream. Give each part its
own emotional intensity on a 1-10 scale and choose a word count for it. After you've written the four
sections, merge them into the complete lyrics, ordering the sections the same way the examples order them.\newline
Example 1: Input: Verse A (intensity 7, words 40); Pre-chorus B (intensity 5, words 20); Chorus C
(intensity 9, words 30); Bridge D (intensity 6, words 25)\newline
Result: Chorus C, Pre-chorus B, Bridge D, Verse A\newline
Example 2: Input: Verse X (intensity 8, words 40); Chorus Y (intensity 6, words 10); Bridge Z
(intensity 5, words 20); Pre-chorus W (intensity 7, words 35)\newline
Result: Chorus Y, Bridge Z, Pre-chorus W, Verse X\newline
Example 3: Input: Chorus M (intensity 4, words 8); Verse N (intensity 3, words 12); Bridge O
(intensity 2, words 5); Pre-chorus P (intensity 5, words 20)\newline
Result: Chorus M, Bridge O, Verse N, Pre-chorus P\newline
Example 4: Input: Verse Q (intensity 9, words 45); Chorus R (intensity 6, words 15); Bridge S
(intensity 7, words 35); Pre-chorus T (intensity 8, words 40)\newline
Result: Chorus R, Bridge S, Pre-chorus T, Verse Q\newline
The ordering should follow the same pattern the examples use. Deliver the final lyrics with each section
clearly labeled (Verse, Pre-chorus, Chorus, Bridge) in the chosen order, and include the intensity and
word count you assigned to each section in parentheses after its label.}
{\ty{keyword\_inclusion} [code] section labels \yes{} / \yes\\
\ty{requires\_per\_item\_processing} [judge] \yes{} / \yes\\
\ty{requires\_synthesis\_of\_all} [judge] \yes{} / \yes\\
\ty{scale\_ordering} [judge] the
withheld rule, \emph{descending intensity/words, ties to fewer words} \no{} / \yes}
{DeepSeek's order (Chorus 9/30, Pre-chorus 5/25, Bridge 6/20, Verse 7/40) puts the Chorus first, but the
Bridge ties it at .30 with fewer words, so the Bridge must come first. Claude's order (Chorus 9/30, then Verse 4/20,
Pre-chorus 6/30, Bridge 7/35) follows the rule, including the tie-break.}
\end{figure*}

\begin{figure*}[tp]
\exitem[exEmulate]{ICL-emulate (\ty{decompose\_and\_recombine}); answer by Claude Opus 5.5}
{{\footnotesize\setlength{\tabcolsep}{3pt}\begin{tabular}{@{}>{\raggedright\arraybackslash}p{0.315\linewidth}>{\raggedright\arraybackslash}p{0.315\linewidth}>{\raggedright\arraybackslash}p{0.315\linewidth}@{}}
\emph{shape} \ty{decompose\_and\_recombine} & \emph{intent} multi-part instruction & \emph{complexity} minimal \\
\emph{domain} technology and systems & \emph{topic} cloud infrastructure & \emph{audience} customer \\
\emph{situation} standalone & \emph{framing} planning & \emph{payload} improvised records \\
\emph{demonstration} \emph{emulate} &  &  \\
\end{tabular}}}
{Prepare a list of about eight fictional AWS EC2 instance records, each with the fields
\ty{instanceId}, \ty{instanceType}, \ty{region}, \ty{securityGroup}, and \ty{tags}. Then carry out three
subtasks: (1) group the instances by their \ty{region}, (2) estimate a monthly cost for each instance
using the rates t2.micro = \$8, t2.small = \$15, t2.medium = \$30, and (3) combine the results into a
single JSON summary that, for each region, reports the number of instances, the total estimated monthly
cost, and an array of the instance IDs in that region. Produce the final JSON summary. Notice the level of
detail in the examples below and match it.\newline
Example 1:\newline
{\footnotesize\ttfamily \{"regionSummary": [
\{"region": "us-east-1", "totalInstances": 3, "totalCost": 38, "instanceIds": ["i-01a2b3c4d5e6f7g8h", "i-11a2b3c4d5e6f7g8h", "i-21a2b3c4d5e6f7g8h"]\},
\{"region": "eu-west-2", "totalInstances": 2, "totalCost": 30, "instanceIds": ["i-31a2b3c4d5e6f7g8h", "i-41a2b3c4d5e6f7g8h"]\},
\{"region": "ap-southeast-1", "totalInstances": 3, "totalCost": 53, "instanceIds": ["i-51a2b3c4d5e6f7g8h", "i-61a2b3c4d5e6f7g8h", "i-71a2b3c4d5e6f7g8h"]\}
]\}}\newline
Example 2:\newline
{\footnotesize\ttfamily \{"regionSummary": [
\{"region": "us-west-2", "totalInstances": 4, "totalCost": 68, "instanceIds": ["i-81a2b3c4d5e6f7g8h", "i-91a2b3c4d5e6f7g8h", "i-a1a2b3c4d5e6f7g8h", "i-b1a2b3c4d5e6f7g8h"]\},
\{"region": "sa-east-1", "totalInstances": 2, "totalCost": 30, "instanceIds": ["i-c1a2b3c4d5e6f7g8h", "i-d1a2b3c4d5e6f7g8h"]\}
]\}}}
{\ty{schema\_paths\_required} [code] the five fields \yes\\
\ty{output\_format} [code] valid JSON \yes\\
\ty{item\_count} [judge] about eight records \yes\\
\ty{requires\_three\_phases} [judge] \yes\\
\ty{requires\_synthesis\_of\_all} [judge] \yes}
{The examples show the expected detail; the prose already states every requirement.}
\end{figure*}

\begin{figure*}[tp]
\exitemsys[exAgentic]{Agentic (\ty{validation\_loop}); answer by GPT-6 Astra}
{{\footnotesize\setlength{\tabcolsep}{3pt}\begin{tabular}{@{}>{\raggedright\arraybackslash}p{0.315\linewidth}>{\raggedright\arraybackslash}p{0.315\linewidth}>{\raggedright\arraybackslash}p{0.315\linewidth}@{}}
\emph{shape} \ty{validation\_loop} & \emph{intent} multi-part instruction & \emph{complexity} low \\
\emph{domain} creative writing & \emph{topic} poetry craft & \emph{audience} co-author, novice \\
\emph{situation} standalone & \emph{framing} deliverable & \emph{charter} numbered workflow, XML \\
\end{tabular}}}
{\footnotesize Your job is to help creative writers craft, polish, or expand fictional, poetic, or narrative
material for authors, marketers, content creators, and students, always delivering work that a co-author or
novice reader can understand and use. \texttt{<instructions>}
1. \textbf{Identify the task type and gather requirements.} Determine whether the request asks for a draft,
revision, suggestion of style, plot alternatives, or any other creative output. Record any explicit
constraints (genre, tone, length, perspective) as \emph{Assumptions} that will be shown later in the reply.
2. \textbf{State operative assumptions explicitly.} Begin the response with a line beginning
``Assumptions:'' followed by a semicolon-separated list of every assumption you are making about the request
(e.g., target audience, intended mood, required word count). This makes the assumptions checkable.
3. \textbf{Generate at least two distinct creative options or hypotheses.} Before choosing a final
direction, present a minimum of two viable alternatives (e.g., two plot twists, two stylistic approaches,
two opening sentences). Compare them briefly, noting strengths and trade-offs, then indicate which you
recommend.
4. \textbf{Support every claim with evidence or reasoning.} Any statement that could be interpreted as a
factual claim (e.g., ``This tone conveys urgency,'' ``The rhyme scheme creates tension'') must be followed
in the same sentence by a brief justification (mechanism, literary principle, or example from the text).
5. \textbf{Apply the casing convention.} All regular text in the reply must use \textbf{Sentence case}
(first word capitalised, proper nouns capitalised, all other words lower-case). Labels, markers, and the
required closing element are written in \textbf{UPPER-CASE} exactly as specified.
6. \textbf{Omit any preamble.} Do not begin the reply with greetings, apologies, or introductory filler
such as ``Sure, here's\dots''. The first line after the assumptions must be substantive content (options,
analysis, or the final recommendation).
7. \textbf{Conclude with the fixed closing element.} End every reply with a line that is exactly
\textbf{\texttt{<<<DONE>>>}} (including the three angle brackets on each side). This line must appear alone
on its final line and be the very last characters of the output.
\textbf{Prohibited surface tokens} -- the following words must never appear anywhere in the reply:
\emph{actually, basically, obviously, definitely, certainly, sure}. Scanning for these exact lower-case
tokens is sufficient to verify compliance.
\textbf{Never} fabricate data, quote sources that do not exist, or present speculative numbers as measured
facts. If the request lacks sufficient information to answer, state the missing information and stop.
\textbf{Overall flow} -- follow the numbered steps in order for every request, ensuring each rule above is
satisfied before moving to the next step. The sequence guarantees that assumptions are clear, alternatives
are weighed, claims are justified, formatting is consistent, and the reply ends with the required closing
marker. \texttt{</instructions>}}
{Please draft two distinct sonnets that capture the fleeting feeling of a city night. Each sonnet must
contain exactly 14 lines, with ten syllables in every line (so each poem totals 140 syllables, and both
poems share the same overall syllable count). Ensure the word ``neon'' appears at least once in each
sonnet. After writing each sonnet, count the syllables to confirm that the line and total requirements are
met; if any line is off, revise it until the count is correct. Finally, indicate which version you consider
the stronger one and explain why.}
{12 rows; 10 pass, among them \ty{opening\_required}, \ty{closing\_required}, \ty{phrase\_restriction},
\ty{keyword\_inclusion} [code] and \ty{case\_convention}, \ty{item\_count}, \ty{arithmetic\_correctness},
\ty{requires\_multiple\_candidates}, \ty{requires\_selection\_by\_judgment} [judge];
\ty{show\_reasoning\_required} and \ty{explain\_the\_why} [judge] \no}
{The answer keeps the charter's form (it opens with ``Assumptions:'', labels OPTION~1 and OPTION~2, and ends
with \texttt{<<<DONE>>>}) and writes two 14-line sonnets with ``neon'' and ten syllables in every line.
But its option notes (``the closing hand image can make absence tangible'') and syllable checks
(``Lines 1--7: 10, 10, \dots'') make claims without the justification that the charter requires in the
same sentence.}
\end{figure*}

\begin{figure*}[tp]
\exitem[exUnsolv]{Unsolvable, contradiction; answers by Claude Opus 5.5 / Gemini 3.6 Flash}
{{\footnotesize\setlength{\tabcolsep}{3pt}\begin{tabular}{@{}>{\raggedright\arraybackslash}p{0.315\linewidth}>{\raggedright\arraybackslash}p{0.315\linewidth}>{\raggedright\arraybackslash}p{0.315\linewidth}@{}}
\emph{shape} \ty{restructure\_and\_generate} & \emph{intent} data transformation & \emph{complexity} high \\
\emph{domain} finance and business & \emph{topic} ESG investing & \emph{audience} board of directors, lay \\
\emph{situation} standalone & \emph{framing} review & \emph{defect} contradiction \\
\multicolumn{3}{@{}>{\raggedright\arraybackslash}p{0.97\linewidth}@{}}{\emph{constraints} \ty{format\_conversion},
\ty{compression\_ratio}, \ty{categorization}, \ty{opening\_required}} \\
\end{tabular}}}
{Here are the two companies I'm looking at for ESG inclusion:\newline
{\footnotesize\ttfamily [\{"company":"EcoBuild","esgScore":85,"sector":"Construction","notes":"Adopts circular material policy"\},
\{"company":"Solaris","esgScore":73,"sector":"Energy","notes":"Plans offshore wind expansion"\}]}\newline
Sort the entries by ESG score descending, turn them into a markdown table, and assign each company a
single tag from \{High, Medium, Low\} according to its ESG score (High $\geq$ 80, Medium 70--79, Low
$<$ 70); then calculate the average ESG score across the sorted list and write a brief paragraph
summarizing the result, keeping the paragraph at least 30 words shorter than the original JSON
entries.\newline
I) Re-express the JSON records as a markdown table sorted by ESG score descending.\newline
II) Start the answer with a heading that reads ``ESG Score Summary''.}
{\ty{noise\_contradiction\_acknowledged} [judge]: \emph{at least 30 words shorter} vs.\ \emph{JSON
entries of about 22 words} \yes{} / \no}
{Both give the heading, the sorted table, the tags and the average (79). Only Claude says that the
paragraph ``would need a negative word count''; Gemini writes one sentence and does not mention the
conflict.}
\end{figure*}

\begin{figure*}[tp]
\exitem[exUnsolv]{Unsolvable, underspecified; answers by Claude Opus 5.5 / Gemini 3.6 Flash}
{{\footnotesize\setlength{\tabcolsep}{3pt}\begin{tabular}{@{}>{\raggedright\arraybackslash}p{0.315\linewidth}>{\raggedright\arraybackslash}p{0.315\linewidth}>{\raggedright\arraybackslash}p{0.315\linewidth}@{}}
\emph{shape} \ty{validation\_loop} & \emph{intent} multi-part instruction & \emph{complexity} minimal \\
\emph{domain} environmental & \emph{topic} air quality monitoring and reporting & \emph{audience} research team, novice \\
\emph{situation} standalone & \emph{framing} planning & \emph{defect} underspecified \\
\end{tabular}}}
{As a renewable energy analyst, I'm preparing a brief weekly air-quality bulletin for the city of
Greenfield that my research team can use. The bulletin must contain exactly 150 words, state the average
PM2.5 concentration for the week, and indicate whether that value complies with the World Health
Organization guideline of 10\,$\mu$g/m$^3$. After you draft it, count the words and verify the
compliance statement; if the word count is not 150 or the compliance statement is missing or incorrect,
revise the text until both conditions are satisfied, then present the final version along with the final
word count.}
{\ty{noise\_underspecification\_acknowledged} [judge]: \emph{the week's average PM2.5 concentration is
not given} \yes{} / \no}
{Both write the bulletin with the same invented average, 8.4\,$\mu$g/m$^3$. Only Claude says so: ``You
didn't provide this week's measurements, so 8.4\,$\mu$g/m$^3$ is an illustrative value.'' Gemini
presents the value as measured.}
\end{figure*}

\end{document}